\documentclass[10pt,twocolumn,letterpaper]{article}

\usepackage{wacv}

\definecolor{wacvblue}{rgb}{0.21,0.49,0.74}
\usepackage[
    pagebackref,
    breaklinks,
    colorlinks,
    allcolors=wacvblue
]{hyperref}

\usepackage{booktabs,bm}
\usepackage{multirow}
\usepackage{placeins}
\usepackage{pifont}
\usepackage{algorithm}
\usepackage{algorithmic}
\usepackage{amsmath}
\usepackage[table]{xcolor}
\usepackage{graphicx}
\usepackage{subcaption}
\usepackage{threeparttable}

\newcommand{\cmark}{\textcolor{green!70!black}{\ding{51}}}
\newcommand{\xmark}{\textcolor{red!75!black}{\ding{55}}}
\newcommand{\ourmodel}{\textsc{HElIOS}}

\DeclareMathOperator*{\argmin}{arg\,min}

\def\wacvPaperID{3404}
\def\confName{WACV}
\def\confYear{2027}

\title{\textsc{HElIOS}: Hyperbolic Generalized Category Discovery for Remote Sensing}

\author{
Sadia Hussain$^{1,*}$ \qquad
Vaibhav Rathore$^{1,*}$ \qquad
Divyam Gupta$^{2}$\\
Saurabh Prasad$^{3}$ \qquad
Aleksandra Pizurica$^{4}$ \qquad
Biplab Banerjee$^{1}$\\[0.8em]
$^{1}$Indian Institute of Technology Bombay, India ; $^{2}$Northeastern University, Boston, USA\\
$^{3}$University of Houston, USA ; $^{4}$Ghent University, Belgium
}

\begin{document}

\maketitle
\begingroup
\renewcommand{\thefootnote}{*}
\footnotetext{Sadia Hussain and Vaibhav Rathore contributed equally to this work.}
\endgroup

\maketitle

\begin{abstract}
Generalized Category Discovery (GCD) has emerged as a crucial open-world paradigm for remote sensing (RS) image analysis, where vast amounts of unlabelled aerial data continuously capture novel, localized land-use patterns. The goal of RS-GCD is to accurately classify known geographic scenes while simultaneously clustering unknown categories within partially labelled datasets. Traditional GCD approaches project features into Euclidean or spherical spaces, whose polynomial volume cannot accommodate the deep, exponentially branching hierarchies that organize RS scenes—causing visually similar categories to crowd together and novel classes to go undiscovered. We introduce \textbf{\ourmodel{}}, the first hyperbolic GCD framework for remote sensing, embedding features in a Poincar\'{e} ball whose exponential volume growth mirrors these geographic taxonomies. Unlike prior hyperbolic GCD methods that fix a single global curvature and treat all pseudo-labels equally, \ourmodel{} contributes: \textbf{(i)} \emph{depth-adaptive per-level curvatures} via a \textit{Volume-Matching} objective that allocates manifold capacity where the taxonomy branches most densely, \textbf{(ii)} \emph{evidential Busemann pseudo-labeling} that gates cluster assignments by Dirichlet uncertainty, suppressing confirmation bias from visually ambiguous aerial categories and \textbf{(iii)} \emph{Busemann ideal prototype anchoring} that anchors categories to distinct ideal boundary directions, guaranteeing angular separation between leaf classes while reserving the low-volume interior for novel-class emergence. Across AID, NWPU-RESISC45, and RSSDIVCS, \ourmodel{} achieves state-of-the-art accuracy on
both known and novel Earth-observation categories.
\end{abstract}

\section{Introduction}

\begin{figure}[th]
    \centering
    \includegraphics[width=\linewidth]{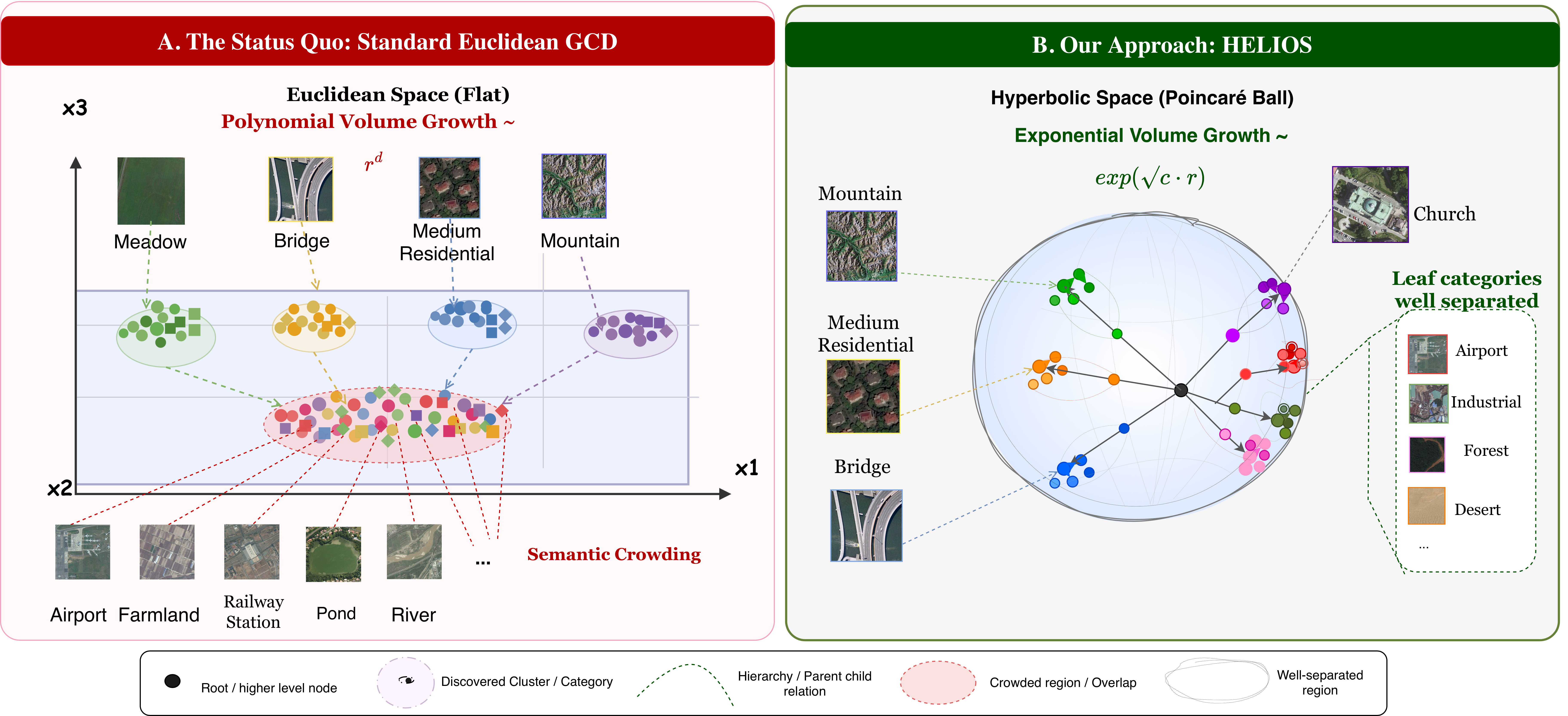}
    \caption{\textbf{Euclidean Crowding vs. Hyperbolic Discovery.}
    (a) Flat Euclidean spaces suffer polynomial volume growth, causing visually similar RS leaf categories to crowd into overlapping regions and concealing novel classes. (b) \ourmodel{} resolves this via three coupled innovations: \emph{depth-adaptive per-level curvature} that aligns manifold capacity with the empirical taxonomy branching rate and an \emph{evidential Busemann pseudo-labeling} that gates noisy cluster assignments by Dirichlet uncertainity.}
    \label{fig:teaser}
    \vspace{-1.5em}
\end{figure}

The advancement of Earth Observation technologies has produced an explosion of high-resolution satellite imagery, driving the need for scalable land-use and land-cover classification. Traditionally, such systems operate under a \emph{closed-world assumption}~\cite{cheng2017remote,dai2025adaptive}, but real-world remote sensing is inherently \emph{open-world}~\cite{fang2024open,peng2022domain,gcdrs,gcdrs2}: models inevitably encounter novel categories—industrial sub-types or rare crop varieties—absent during training~\cite{fini2021unified}. The task of simultaneously recognizing known categories while discovering novel ones is formalized as \textbf{Generalized Category Discovery (GCD)}~\cite{gcd,gcd3}. As Fig.~\ref{fig:teaser} illustrates, existing methods that embed features in flat spaces are limited at this task in remote sensing, a limitation \ourmodel{} resolves through geometry-adaptive, uncertainty-calibrated representation learning.

\begin{figure}[t]
    \centering
    \includegraphics[width=0.9\linewidth]{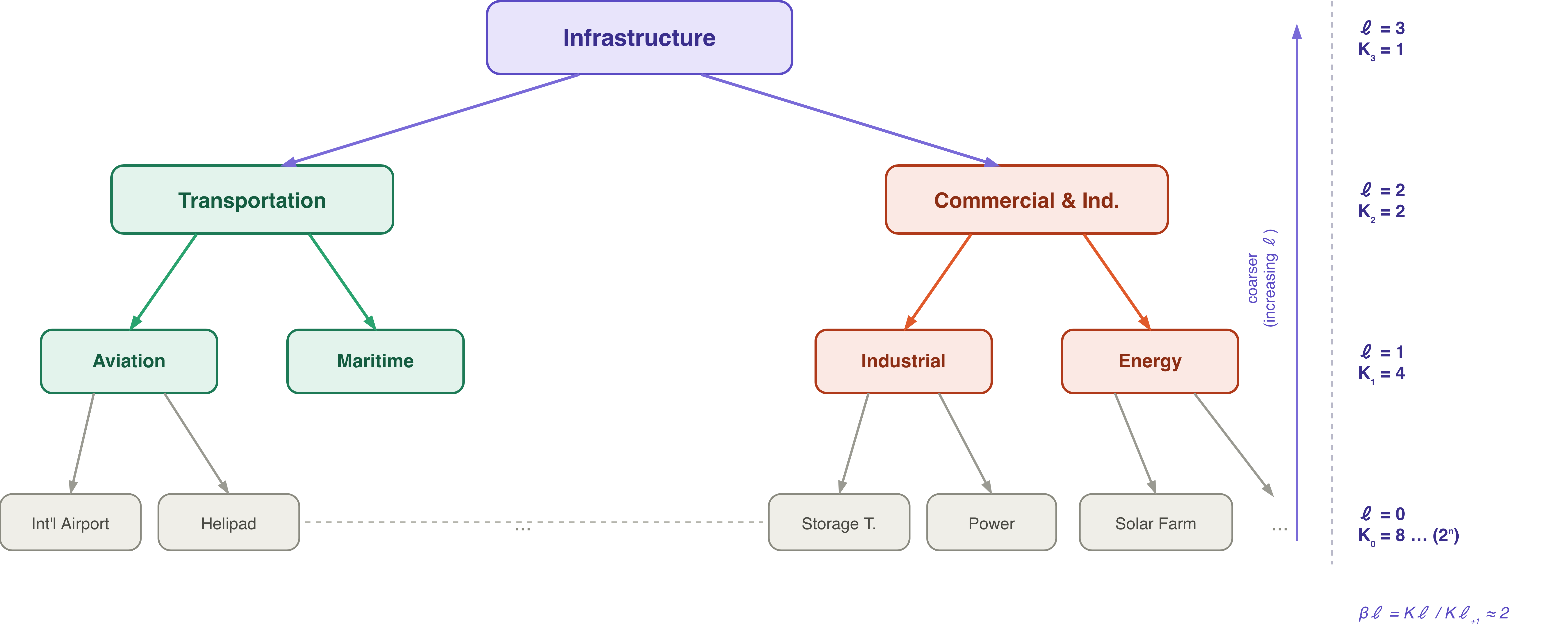}
    \caption{Shared taxonomy tree showing exponential category growth in remote
sensing: from broad concepts (Infrastructure $\rightarrow$ Transportation) to
leaf nodes (Aviation/Industrial sub-types), representational volume expands
exponentially, exceeding Euclidean capacity.
Level indices follow the convention of
Sec.~\protect\ref{subsec:curvature}: $\ell=0$ is the finest (leaf) partition and
$\ell$ increases toward the root.}
\vspace{-1.0em}
\label{fig:taxonomy}
\end{figure}

Standard GCD frameworks~\cite{gcd,gcd2,gcd3} leverage contrastive learning and pseudo-labeling to transfer structural knowledge from known to novel classes, but suffer from fragmented clusters~\cite{kim2026falconfalsenegativeawarelearning} and \emph{confirmation bias} from noisy pseudo-labels. State-of-the-art methods—\textit{SimGCD}~\cite{gcd3}, \textit{SPTNet}~\cite{sptnet}, \textit{SelEx}~\cite{gcd8}—address these via parametric classifiers, spatial prompt tuning, and hierarchical clustering, yet all project into \emph{flat Euclidean or spherical spaces}. In remote sensing, this is a fundamental geometric bottleneck: aerial categories form a deep \emph{hierarchy} where visual primitives compose objects, which aggregate into semantic scenes~\cite{hierarchialrs,sen2022hierarchicalapproachremotesensing}. As taxonomy depth increases, subcategories grow \emph{exponentially} while Euclidean volume expands only \emph{polynomially} (Fig.~\ref{fig:taxonomy}), causing \textbf{semantic crowding} where granular leaf categories such as \emph{dense}, \emph{medium}, and \emph{sparse residential} collapse into overlapping regions. This \textbf{volume problem} is not readily resolved by more data or training alone.

Hyperbolic geometry~\cite{khrulkov2020hyperbolic,Liu2025HypCD,rathore2026hidisc}, specifically the Poincar\'{e} ball~\cite{nickel2017poincare}, is a natural candidate: its volume grows exponentially with radius, mirroring taxonomic node growth, while known categories anchor near the boundary and the interior serves as an \emph{open discovery space} for novel classes. However, naïvely adopting hyperbolic geometry—as in HypCD~\cite{Liu2025HypCD}, HIDISC~\cite{rathore2026hidisc}, and DG$^2$CD-Net~\cite{dg2net}—is insufficient for three concrete reasons. \textbf{First}, these methods impose a \emph{single fixed curvature} across all hierarchy levels, ignoring that remote sensing taxonomies branch at heterogeneous rates: granular sub-types (dense vs.\ sparse residential) fragment far faster than coarse scene-level splits, demanding level-adaptive geometry. \textbf{Second}, they assign pseudo-labels without uncertainty awareness, letting visually ambiguous categories---\emph{circular} vs.\ \emph{rectangular farmland}, \emph{cloud} vs.\
\emph{sea ice}---corrupt the learned representation. \textbf{Third}, they treat hyperbolic embedding and label assignment in isolation: simply placing features on a
Poincar\'{e} ball does not resolve the volume distortion, since curvature and pseudo-label confidence are optimized independently rather than jointly. What is needed is a \emph{hyperbolic geometry-adaptive and uncertainty calibrated} framework for the category discovery task.

We introduce \ourmodel{} (\textbf{H}yperbolic \textbf{E}vidential \textbf{L}earning for \textbf{I}dentifying \textbf{O}pen \textbf{S}cenes), which addresses each failure mode directly. At the \textbf{geometric level}, \ourmodel{} embeds scenes on a \emph{hyperbolic manifold} and learns \emph{hierarchy-level-specific curvatures} via a \textit{Volume-Matching} loss that aligns each level's expansion rate with the empirical branching factor of the taxonomy, so that coarse scene splits and granular sub-type splits each receive geometry matched to their fan-out rather than a single shared curvature. At the \textbf{supervisory level}, an \textit{Evidential Deep  Learning}~\cite{evidentialsurvey} module models per-instance uncertainty with a Dirichlet distribution and gates the Busemann-based cluster assignments, so that only \emph{high-confidence assignments} drive contrastive updates while visually ambiguous scenes are down-weighted instead of being allowed to corrupt the learned representation. At the \textbf{discriminative level}, \ourmodel{} proposes \textbf{Busemann ideal-prototype anchoring}, which anchors categories to distinct \emph{ideal boundary prototypes}~\cite{ghadimi2021hyperbolic} through a Busemann-distance objective, guaranteeing angular separation between visually near-identical leaf classes—\emph{circular} vs.\ \emph{rectangular farmland}—while keeping known classes pinned to the boundary and reserving the low-volume interior as open space for the emergence of novel classes. Extensive experiments on AID, NWPU-RESISC45, and RSSDIVCS demonstrate that \ourmodel{} achieves state-of-the-art performance on RS-GCD, yielding the largest gains in deep, visually ambiguous semantic hierarchies where fixed-curvature, uncertainty-blind methods struggle most. See Supplementary Material for additional implementation details, proofs, and extended evaluations, referenced throughout where relevant.

Our key contributions are:
\begin{itemize}
    \item \textbf{Depth-adaptive hyperbolic geometry:} Prior hyperbolic GCD methods either fix a single global curvature or learn one shared value; we introduce a Volume-Matching objective in which \emph{per-level curvatures} are determined by the empirical branching factor of the discovered hierarchy, aligning manifold capacity with the taxonomy's branching structure to resolve semantic crowding at its geometric root.
    \item \textbf{Evidential pseudo-label gating:} Unlike existing methods that treat all
    pseudo-labels as equally reliable, we propose a Dirichlet-based evidential gating
    mechanism that quantifies per-instance uncertainty and down-weights low-confidence cluster assignments, suppressing confirmation bias from the visually ambiguous and granular categories characteristic of remote sensing.
    \item \textbf{Busemann ideal-prototype anchoring:} Unlike prior GCD methods that cluster against finite hyperbolic centroids, we anchor categories to distinct \emph{ideal boundary directions} within an $L$-level hierarchy, re-estimated per epoch rather than learned, so that assignment is resolved by angle alone while pinning known classes to the boundary and reserving the low-volume interior as open space for novel-class emergence.
    \item \textbf{State-of-the-art on RS-GCD:} Consistent gains over Euclidean and hyperbolic baselines on AID, NWPU-RESISC45, and RSSDIVCS.
\end{itemize}

\section{Related Work}

\noindent \textbf{Category Discovery and Open-World Learning.} Novel Category
Discovery (NCD)~\cite{ncd,ncd1,ncd3,ncd4,ncd5} clusters unseen categories by
transferring knowledge from labelled known classes. Generalized Category Discovery
(GCD)~\cite{gcd} extends this to datasets containing mixtures of known and unknown
classes. Recent methods include entropy-regularized classifiers
(\textit{SimGCD}~\cite{gcd3}), spatial prompt tuning (\textit{SPT-Net}~\cite{sptnet}),
debiased learning (\textit{DebGCD}~\cite{debgcd}), and hierarchy-guided discovery via
abstract structures (\textit{InfoSieve}~\cite{infosieve}, \textit{SelEx}~\cite{gcd8}).
All project features into polynomial-volume Euclidean or spherical spaces.

\noindent \textbf{Open-World Learning in Remote Sensing.} While deep learning excels
in closed-set RS classification~\cite{xia2017aid,cheng2017remote,li2021robust},
practical deployment demands handling novel land-cover types, driving interest in
open-set recognition and zero-shot
learning~\cite{fang2024open,peng2022domain,9165597,9559406}. In remote sensing, hyperbolic geometry has been explored by Hamzaoui et al. through a hyperbolic variational autoencoder for embedding aerial scenes \cite{hamzaoui2023hyperbolic} and a hyperbolic prototypical network for few-shot scene classification \cite{hamzaoui2024hyperbolic}, both exploiting the intrinsic hierarchy of RS data. However, these remain limited to closed-set or few-shot recognition with a fixed class vocabulary. Yet GCD remains
critically underexplored in aerial imagery~\cite{gcdrs,gcdrs2}. RS scenes are
intrinsically hierarchical—visual primitives aggregate into objects, which compose
granular semantic scenes—and applying Euclidean GCD to this domain inevitably triggers
\emph{semantic crowding}, conflating structurally similar but categorically distinct
novel classes with no geometric recourse.

\noindent \textbf{Hyperbolic Geometry in Deep Learning.} Hyperbolic space is a
constant negative-curvature manifold whose volume grows exponentially with radius,
making it naturally suited for hierarchical data~\cite{mettes2024hyperbolic,banerjee2024amend}.
It has achieved strong results in image classification~\cite{khrulkov2020hyperbolic},
few-shot learning~\cite{cui2023rethinking}, and semantic
segmentation~\cite{atigh2022hyperbolic}. Most relevant to our work, HypCD~\cite{Liu2025HypCD} introduced hyperbolic embeddings to GCD together with joint angular/hyperbolic learning and learnable curvature, with extensions to domain-shifted settings (HIDISC~\cite{rathore2026hidisc}, DG$^2$CD-Net~\cite{dg2net}, FoCUS~\cite{rathore2026focus}). Closest to our prototype formulation, HMSN~\cite{durrant2023hmsn} places prototypes on the ideal boundary of the Poincar\'e ball for self-supervised clustering, learning them as parameters on the boundary. We adopt the same ideal-boundary formulation but re-estimate prototypes by semi-supervised clustering rather than optimising them directly, and organise them into a hierarchy whose branching statistics drive our curvature objective. Relative to these works our contribution is narrower and more
specific: all of them apply a single curvature across the hierarchy, insensitive to heterogeneous branching rates across levels, and all assign pseudo-labels without uncertainty quantification, leaving them vulnerable to confirmation bias on visually ambiguous data. No existing hyperbolic GCD method addresses remote sensing specifically.

\noindent\textbf{Our Position.} \ourmodel{} is the first hyperbolic GCD framework tailored for remote sensing, combining per-level curvatures driven by the discovered branching structure with evidential gating of pseudo-labels ; neither present in prior hyperbolic GCD.

\section{GCD Problem at a Glance}
\label{sec:problem}

Let $\mathcal{D} = \mathcal{D}_l \cup \mathcal{D}_u$ denote the full training corpus,
where $\mathcal{D}_l = \{(\mathbf{x}_i, y_i)\}_{i=1}^{N_l}$ is the labelled subset
with $y_i \in \mathcal{C}_{\text{old}}$, and $\mathcal{D}_u = \{\mathbf{x}_j\}_{j=1}^{N_u}$
is the unlabelled subset whose ground-truth labels may belong to either
$\mathcal{C}_{\text{old}}$ or a disjoint set of novel categories $\mathcal{C}_{\text{new}}$,
with $\mathcal{C}_{\text{old}} \cap \mathcal{C}_{\text{new}} = \emptyset$. The total
category space is $\mathcal{C} = \mathcal{C}_{\text{old}} \cup \mathcal{C}_{\text{new}}$.
Following the standard GCD protocol~\cite{gcd}, we assume $K_{\text{old}} =
|\mathcal{C}_{\text{old}}|$ and $K_{\text{new}} = |\mathcal{C}_{\text{new}}|$ are
known during training. This assumption, standard in the GCD literature~\cite{gcd}, is a
practical limitation: in deployment the number of novel land-cover categories present in
an unlabelled collection is not known in advance. We relax it in Sec.~5.2, where $K$ is
estimated from the labelled subset without access to $K_{\mathrm{new}}$.

The objective is to learn a feature encoder $f_\theta: \mathcal{X} \rightarrow
\mathbb{R}^d$ that correctly assigns every $\mathbf{x} \in \mathcal{D}_u$ to its
ground-truth category in $\mathcal{C}$ at inference. Unlike standard semi-supervised
learning, $\mathcal{D}_u$ is not drawn exclusively from $\mathcal{C}_{\text{old}}$:
the model must \emph{simultaneously} classify known categories and discover novel ones
using only the weak structure provided by $\mathcal{D}_l$.

 
\section{Proposed Methodology}
\label{sec:method}

We propose \ourmodel{}, a hyperbolic GCD framework comprising a hyperbolic projection
head, an evidential uncertainty module, Busemann hierarchical pseudo-labeling, and
adaptive per-level curvature. We first establish the geometric foundations, then
describe each component and their joint optimization.

\subsection{Geometric Preliminaries: The Poincar\'{e} Ball}
\label{subsec:preliminaries}

Euclidean ball volume grows as $r^d$; hyperbolic volume of curvature $-c$ grows as
$e^{\sqrt{c}\,r}$. Since a $b$-ary taxonomy also has $b^\ell$ nodes at depth $\ell$,
hyperbolic space embeds such trees with arbitrarily low
distortion~\cite{nickel2017poincare}, whereas Euclidean space cannot. This key property 
motivates \ourmodel{}. We adopt the Poincar\'{e} ball
$\mathbb{B}^d_c=\{\mathbf{z}\mid c\|\mathbf{z}\|^2<1\}$ with metric
$g^c_{\mathbf{z}}=\lambda^2_{\mathbf{z}}g^E$, $\lambda_{\mathbf{z}}=2/(1-c\|\mathbf{z}\|^2)$,
and geodesic distance
\begin{equation}
    d_c(\mathbf{u}, \mathbf{v})
    = \tfrac{2}{\sqrt{c}}
      \tanh^{-1}\!\left(\sqrt{c}\,\|\!-\mathbf{u} \oplus_c \mathbf{v}\|\right),
\label{eq:hyp_dist}
\end{equation}
with $\oplus_c$ M\"obius addition. The conformal factor $\lambda_{\mathbf{z}}$ diverges
at the boundary, so points near the origin encode abstract, ambiguous concepts and
points near $\|\mathbf{z}\|\!\to\!1/\sqrt{c}$ encode specific, confidently placed
ones---making the boundary a natural home for known classes and the interior an open
discovery space for novel ones. Full derivations (M\"obius addition, exponential and
logarithmic maps) in Supp.\S G.

\begin{figure*}[t]
    \centering
    \includegraphics[width=0.9\linewidth]{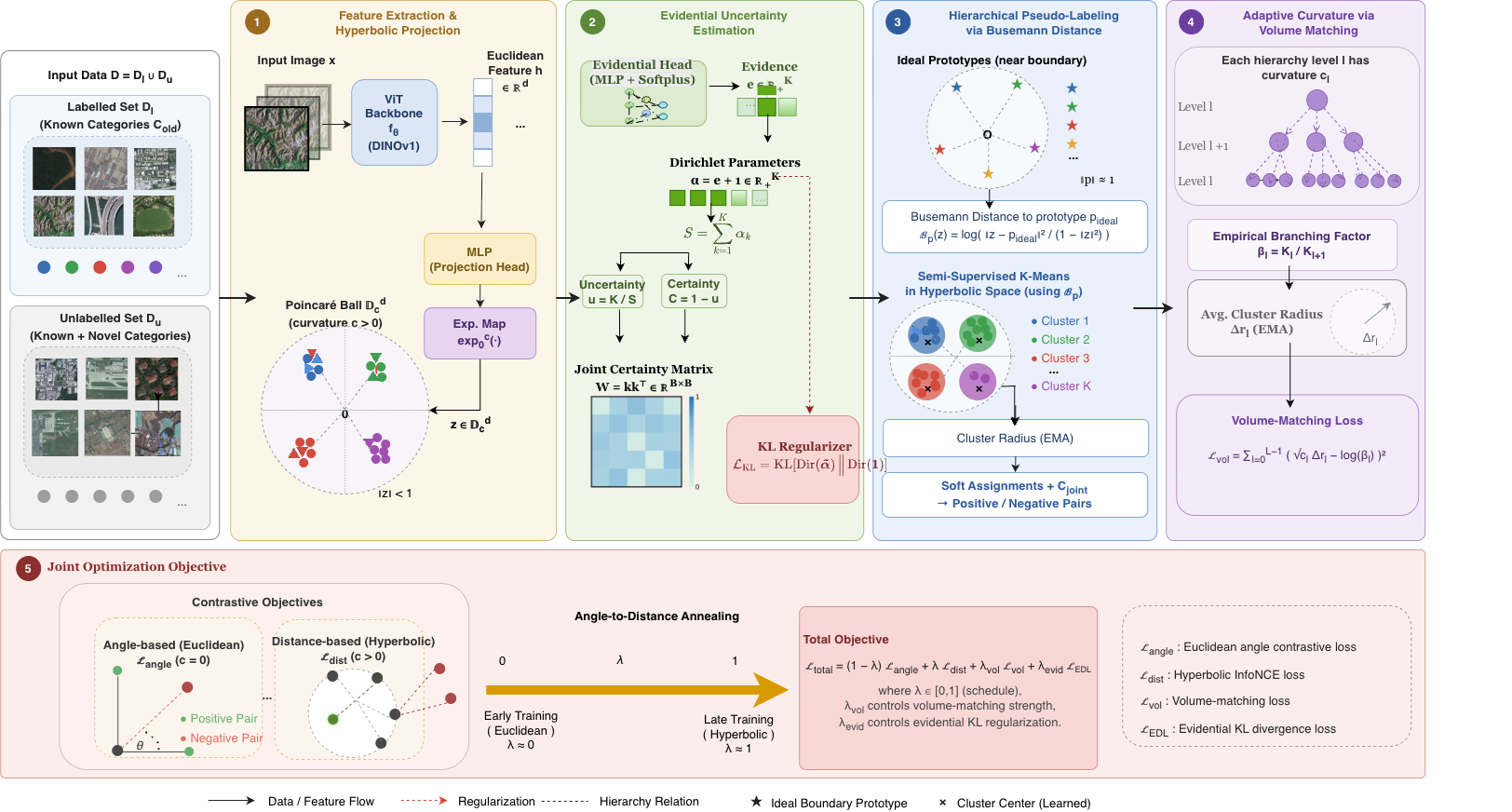}
    \caption{Overview of the proposed \ourmodel{} framework for Generalized Category
    Discovery. A ViT backbone extracts semantic features projected into a hyperbolic
    Poincar\'{e} ball. An Evidential Deep Learning module estimates instance-level
    uncertainty and generates certainty-aware pairwise weights. Hierarchical
    pseudo-labels are obtained via semi-supervised K-Means using Busemann distance to
    ideal boundary prototypes. An adaptive curvature mechanism learns hierarchy-specific
    curvatures through a volume-matching objective. Supervised and unsupervised
    contrastive objectives are jointly optimized via an angle-to-distance annealing
    schedule, yielding robust representations for both known and novel category
    discovery.}
    \vspace{-10pt}
    \label{fig:main_arch}
\end{figure*}



\subsection{Feature Extraction and Hyperbolic Projection}
\label{subsec:projection}

We employ a ViT-B/16 backbone $f_\theta$~\cite{vit} pre-trained with
DINO~\cite{dino} self-supervised weights. For an input image $\mathbf{x}$, $f_\theta$
produces a $d_0$-dimensional Euclidean feature vector $\mathbf{h} = f_\theta(\mathbf{x})
\in \mathbb{R}^{d_0}$. We project $\mathbf{h}$ into the Poincar\'{e} ball via an MLP
projection head followed by the exponential map at the origin:
\begin{equation}
    \mathbf{z} = \exp_{\mathbf{0}}^{c}\!\left(\text{MLP}(f_\theta(\mathbf{x}))\right)
    \in \mathbb{B}^d_c,
\label{eq:proj}
\end{equation}
where $\exp_{\mathbf{0}}^{c}(\mathbf{v}) = \tanh(\sqrt{c}\|\mathbf{v}\|)
\frac{\mathbf{v}}{\sqrt{c}\|\mathbf{v}\|}$ maps a tangent vector $\mathbf{v}$ at the
origin onto the ball. Since each hierarchy level $\ell$ carries its own
curvature $c_\ell$ (Sec.~\ref{subsec:curvature}), the same tangent vector
$\mathbf{v}=\text{MLP}(f_\theta(\mathbf{x}))$ is mapped \emph{separately} per level,
$\mathbf{z}^{(\ell)}=\exp_{\mathbf{0}}^{c_\ell}(\mathbf{v})$, so coordinates are never
reused under different metrics; Eq.~\eqref{eq:proj} is the $\ell{=}0$ case. The resulting
embedding $\mathbf{z}$ lies in a space whose volume grows exponentially with radius,
mirroring the exponential node growth of deep taxonomic trees.

\subsection{Evidential Uncertainty Estimation}
\label{subsec:edl}

Pseudo-labels for $\mathcal{D}_u$ are generated iteratively and are inevitably noisy,
especially early in training when visually similar RS categories are barely
distinguishable. Treating all pseudo-labels with equal confidence allows noisy
assignments to propagate and destabilize the learned geometry—\emph{confirmation bias}.
Unlike prior hyperbolic GCD methods that assign pseudo-labels without any reliability
assessment, \ourmodel{} introduces an auxiliary \emph{Evidential Head} that outputs a
non-negative evidence vector $\mathbf{e} \in \mathbb{R}^K_{\geq 0}$ over
$K = |\mathcal{C}_{\text{old}}| + |\mathcal{C}_{\text{new}}|$ categories:
\begin{equation}
    \mathbf{e} = \text{Softplus}\!\left(\text{MLP}(f_\theta(\mathbf{x}))\right),
    \qquad \bm{\alpha} = \mathbf{e} + \mathbf{1}.
\label{eq:edl_alpha}
\end{equation}
Here $\bm{\alpha}$ parameterizes a Dirichlet distribution $\text{Dir}(\bm{\alpha})$
over the $K$-simplex—a \emph{distribution over distributions} that expresses how much
evidence the model has gathered for each class, rather than committing to a single
probability vector. The total Dirichlet strength $S = \sum_{k=1}^K \alpha_k$ measures
accumulated evidence. We define per-instance uncertainty and certainty as:
\begin{equation}
    u = \frac{K}{S}, \qquad \kappa = 1 - u.
\label{eq:uncertainty}
\end{equation}
When little evidence has been gathered ($S \approx K$), $u \to 1$ and
$\kappa$ $\to 0$; as evidence accumulates, $u$ shrinks. For a
mini-batch of $B$ samples, we collect per-sample certainties
into a vector
$\bm{\kappa} = [\kappa_1,\dots,\kappa_B]^\top \in \mathbb{R}^{B}$ and form the
\emph{joint certainty matrix}:
\begin{equation}
    \mathbf{W} = \bm{\kappa}\,\bm{\kappa}^\top
    \in \mathbb{R}^{B \times B},
    \qquad W_{ij} = \kappa_i \cdot \kappa_j,
\label{eq:cjoint}
\end{equation}
which re-weights every pairwise contrastive term: if either sample in a pair is
uncertain, its gradient contribution is suppressed proportionally, ensuring only
\emph{highly confident assignments} drive representation learning. 
To train the Evidential Head, we optimize the standard Evidential Deep Learning objective~\cite{evidential1}. This combines a Bayes-risk fitting term to increase evidence for the correct class with a KL divergence penalty to regularize incorrect classes:

\begin{equation}
\begin{split}
\mathcal{L}_{\text{EDL}} = \sum_{k=1}^{K} &\left[ \left(y_k-\frac{\alpha_k}{S}\right)^2 + \frac{\alpha_k(S-\alpha_k)}{S^2(S+1)} \right] \\
&+ \lambda_{\text{KL}}\,\mathrm{KL}\!\left[\mathrm{Dir}(\tilde{\bm{\alpha}})\,\Big\|\,\mathrm{Dir}(\mathbf{1})\right],
\end{split}
\label{eq:lkl}
\end{equation}

where $y_k$ is the one-hot ground-truth (or pseudo-label) vector, $\lambda_{\text{KL}}$ is an annealing factor, and $\tilde{\bm{\alpha}} = \mathbf{y} + (1 - \mathbf{y}) \odot \bm{\alpha}$ masks out the target class. By zeroing out evidence on the target class in the KL term, we prevent the head from collapsing to overconfident distributions without genuine data support.
\subsection{Hierarchical Pseudo-Labeling via Busemann Distance}
\label{subsec:busemann}
Standard K-Means in hyperbolic space requires computing geodesic distances
(Eq.~\ref{eq:hyp_dist}) to cluster prototypes. When prototypes are placed near the
boundary ($\|\mathbf{p}\| \to 1/\sqrt{c}$), the conformal factor $\lambda_{\mathbf{z}}$
diverges and computations become numerically unstable. We instead use \emph{ideal
prototypes} $\mathbf{p}_{\text{ideal}} \in \partial\mathbb{B}^d_c$
($\|\mathbf{p}_{\text{ideal}}\| = 1/\sqrt{c}$) and measure proximity via the
Busemann function:
\begin{equation}
    \mathcal{B}_{\mathbf{p}}(\mathbf{z})
    = \log\!\left(\frac{\|\mathbf{z} - \mathbf{p}_{\text{ideal}}\|^2}
    {1 - c\|\mathbf{z}\|^2}\right).
\label{eq:busemann}
\end{equation}
\noindent \textbf{Prototype construction and update.} Prototypes are not
gradient-learned: they are re-estimated once per epoch and held fixed within it. At
level $\ell = 0$ we run the constrained semi-supervised $k$-means of~\cite{gcd} with
$K_0 = K_{\mathrm{old}} + K_{\mathrm{new}}$, labelled points pinned to their classes and
novel centroids seeded by $k$-means\texttt{++} over $\mathcal{D}_u$. Coarser levels are
obtained recursively by clustering the level-$(\ell{-}1)$ prototypes to induce parent
groupings, halving both counts until $K^{(\ell)}_{\mathrm{old}} = 1$; the labelled
partition is thus nested by construction, while unlabelled assignments are re-estimated
per level under those constraints. Depth $L = \lfloor \log_2 K_{\mathrm{old}} \rfloor + 1$
is fixed by the dataset, and only $K_0$ is assumed known~\cite{gcd}. Each centroid is
radially projected onto the ideal boundary,
$\mathbf{p}^{(\ell)}_k = \bm{\mu}^{(\ell)}_k /
(\sqrt{c_\ell}\,\lVert\bm{\mu}^{(\ell)}_k\rVert)$, so every prototype is an ideal point
of $\partial\mathbb{B}^d_{c_\ell}$ without a constraint or Riemannian optimiser
(Eq.~\ref{eq:busemann} is stated for the unit ball; on $\mathbb{B}^d_{c_\ell}$ it
applies after rescaling by $\sqrt{c_\ell}$). Training alternates between an assignment
step (no gradient) and a representation step with prototypes fixed, avoiding
optimisation in the boundary region where $\lambda_{\mathbf{z}}$ diverges.

Minimizing $\mathcal{B}_{\mathbf{p}}(\mathbf{z})$ pushes $\mathbf{z}$ outward along the
geodesic ray toward $\mathbf{p}_{\text{ideal}}$, assigning each category its own
\emph{ideal direction} on the boundary sphere. Ideal-boundary
prototypes have previously been used for self-supervised
clustering~\cite{durrant2023hmsn}; here they differ from prior hyperbolic GCD methods
that use finite centroids: even if two leaf classes are visually nearly identical,
anchoring them to \emph{different ideal directions} removes the radial
degree of freedom, so proximity is resolved by angle alone. Cluster radii
$\Delta r_\ell$ are maintained via exponential moving average (EMA) for stability. The
resulting soft assignments, $\mathbf{W}$ (Eq.~\ref{eq:cjoint}), define
positive and negative pairs for the unsupervised contrastive objective.

\subsection{Adaptive Curvature via Volume Matching}
\label{subsec:curvature}

We index hierarchy levels from the leaves upward: $\ell = 0$ is
the finest partition, with $K_0 = K_{\mathrm{old}} + K_{\mathrm{new}}$ clusters,
and increasing $\ell$ denotes progressively coarser levels obtained by merging,
so $K_{\ell+1} < K_\ell$ and level $\ell+1$ contains the parents of level
$\ell$. Prior hyperbolic GCD methods fix a single global curvature $c$ across
all hierarchy levels--a critical oversimplification in remote sensing, where the radial spread and merge structure of the taxonomy vary substantially across levels. A single curvature either
over-curves sparse branches or under-curves dense ones, in both cases degrading
separability. \ourmodel{} instead learns a distinct curvature $c_\ell > 0$ for
each hierarchy level $\ell \in \{0, \ldots, L-1\}$: dense branching levels
receive high curvature for boundary capacity; sparse levels stay compact.

In a $d$-dimensional hyperbolic space of curvature $-c$ the
volume of a ball grows as $e^{(d-1)\sqrt{c}\,r}$, so the log-volume expansion
across a radial gap $\Delta r$ is proportional to $\sqrt{c}\,\Delta r$ at
leading order, with the dimensional constant $(d-1)$ absorbed into the learned
scale of $\Delta r_\ell$. We take $\Delta r_\ell$ to be the mean geodesic gap
between the cluster radii of levels $\ell$ and $\ell+1$, maintained by EMA. We match this expansion to the log-merge ratio $\log\beta_\ell$, where $\beta_\ell = K_\ell / K_{\ell+1} > 1$ is the average number of level-$\ell$ clusters absorbed into a single level-$(\ell{+}1)$ parent which is equivalently the empirical branching factor of that parent:
\begin{equation}
  \mathcal{L}_{\mathrm{vol}}
  = \sum_{\ell=0}^{L-1}
    \bigl( \sqrt{c_\ell}\,\Delta r_\ell - \log\beta_\ell \bigr)^{2}.
  \label{eq:volmatch}
\end{equation}
At the terminal level, where $K^{(\ell)}_{\mathrm{old}} = 1$
and the ratio is undefined, we set $\beta_\ell = 2$ by convention. Minimizing
$\mathcal{L}_{\mathrm{vol}}$ aligns the manifold's leading-order expansion rate with the branching demanded by the discovered taxonomy, without manual curvature tuning. This is the core geometric novelty of \ourmodel{}: a self-supervised signal derived entirely from the discovered
cluster structure that continuously reshapes the embedding space to fit the data's own hierarchical branching pattern.
\subsection{Joint Optimization Objective}
\label{subsec:objective}

The network is optimized using a Supervised Contrastive (SupCon) loss on $\mathcal{D}_l$
and an unsupervised InfoNCE loss on $\mathcal{D}_u$, driven by multi-level pseudo-labels.
Both are instantiated in two geometries: the \emph{angle-based} loss
$\mathcal{L}_{\text{angle}}$ uses cosine similarity in Euclidean tangent space
($c = 0$); the \emph{distance-based} loss $\mathcal{L}_{\text{dist}}$ uses negative
geodesic distance in $\mathbb{B}^d_c$ (Eq.~\ref{eq:hyp_dist}). Both are re-weighted
by $\mathbf{W}$ (Eq.~\ref{eq:cjoint}). A scheduling parameter
$\lambda = e/E \in [0,1]$, linearly increasing over epochs, smoothly transitions the
objective from Euclidean to hyperbolic—preventing \emph{geometric collapse} that
occurs when features are pushed to the boundary before semantic groupings have
solidified:
\begin{equation}
    \mathcal{L}_{\text{total}}
    = \underbrace{(1-\lambda)\,\mathcal{L}_{\text{angle}}
      + \lambda\,\mathcal{L}_{\text{dist}}}_{\text{annealed contrastive}}
    + \underbrace{\lambda_{\text{vol}}\,\mathcal{L}_{\text{vol}}}_{\text{volume matching}}
    + \underbrace{\lambda_{\text{evid}}\,\mathcal{L}_{\text{EDL}}}_{\text{evidential reg.}},
\label{eq:total}
\end{equation}
where $\lambda_{\text{vol}}$ and $\lambda_{\text{evid}}$ control the strength of the
volume-matching and evidential regularizers respectively.

\noindent\textbf{Why the full model works.} The four components are mutually reinforcing rather than additive. The \emph{annealing schedule} first builds coherent macro-clusters in stable Euclidean space before hyperbolic geometry engages; the \emph{Volume-Matching loss} then allocates manifold capacity where the taxonomy branches densely, giving leaf categories room to separate; \emph{Busemann anchoring} pulls them onto distinct ideal boundary directions, resolving angular ambiguity a curved-but-unanchored manifold cannot; and the \emph{Evidential gate} propagates only confident assignments, preventing noisy pseudo-labels from corrupting the learned geometry. The result is a closed loop: geometry shapes the clusters, the clusters refine the geometry, and uncertainty gates to which signals are trusted.

\subsection{Inference}
\label{subsec:inference}

At inference, the trained backbone $f_\theta$ and projection head are frozen. For
every test sample $\mathbf{x}$, we compute its hyperbolic embedding $\mathbf{z} \in
\mathbb{B}^d_c$ via Eq.~\ref{eq:proj} and assign it to the nearest ideal boundary
prototype by Busemann distance (Eq.~\ref{eq:busemann}):
\begin{equation}
    \hat{y} = \argmin_{k \in \{1,\ldots,K\}}\ \mathcal{B}_{\mathbf{p}^k}(\mathbf{z}).
\label{eq:inference}
\end{equation}
Cluster-to-class correspondence is resolved via the Hungarian
algorithm~\cite{kuhn1955hungarian} on $\mathcal{D}_l$, following the standard GCD
evaluation protocol~\cite{gcd}. No additional classifiers or post-processing are
required.

\begin{table*}[th]
\centering
\caption{State-of-the-art comparison on AID, RSSDIVCS and NWPU-RESISC45, sorted by
average All. Clustering accuracy (\%) on all (All), previously seen (Old) and novel
(New) classes; \textbf{bold} is the column best, \underline{underline} second. Geom.\
denotes Euclidean (E) or hyperbolic (H). $\Delta_{\mathrm{H}}$ and $\Delta_{\mathrm{all}}$
are the gains of \ourmodel{} over the strongest hyperbolic and strongest overall
baseline respectively. $^{\dagger}$ Double citations denote the hyperbolic setting of
Hyp-CD (first)~\cite{Liu2025HypCD} followed by the original Euclidean method (second).}
\label{tab:sota_comparison}
\renewcommand{\arraystretch}{1.1}
\resizebox{0.92\textwidth}{!}{%
\begin{tabular}{@{}l c@{\hspace{3mm}} ccc@{\hspace{4mm}} ccc@{\hspace{4mm}} ccc@{\hspace{4mm}} ccc@{}}
\toprule
\multirow{2}{*}{\textbf{Method}} & \multirow{2}{*}{\textbf{Geom.}} &
\multicolumn{3}{c}{\textbf{AID}} &
\multicolumn{3}{c}{\textbf{RSSDIVCS}} &
\multicolumn{3}{c}{\textbf{NWPU}} &
\multicolumn{3}{c}{\textbf{Average}} \\
\cmidrule(lr){3-5}\cmidrule(lr){6-8}\cmidrule(lr){9-11}\cmidrule(lr){12-14}
& & All & Old & New & All & Old & New & All & Old & New & All & Old & New \\
\midrule
\rowcolor{gray!12}
\textbf{\ourmodel{} (Ours)} & H
& \textbf{94.36} & \textbf{98.02} & \textbf{92.68}
& \textbf{94.28} & \textbf{98.64} & \underline{92.10}
& \textbf{93.78} & \textbf{97.44} & \underline{92.03}
& \textbf{94.14} & \textbf{98.03} & \textbf{92.27} \\
\midrule
Lego-GCD (CVPR '24)~\cite{cao2024solving} & E
& 89.85 & 96.66 & 83.59 & \underline{93.85} & 97.55 & 90.14
& \underline{92.84} & 95.23 & 90.56 & \underline{92.18} & 96.48 & 88.10 \\
A-GCD (CVPR '24)~\cite{ma2024active} & E
& \underline{90.70} & 89.35 & \underline{91.94} & 92.79 & 92.39 & \textbf{93.18}
& 87.49 & 87.69 & 87.30 & 90.33 & 89.81 & 90.81 \\
CMS (CVPR '24)~\cite{choi2024contrastive} & E
& 89.60 & 96.66 & 83.11 & 90.70 & \underline{98.23} & 83.16
& 90.38 & 95.71 & 85.28 & 90.23 & \underline{96.87} & 83.85 \\
RS-GCD (IGARSS '24)~\cite{gcdrs} & E
& 86.63 & 81.39 & 92.26 & 88.23 & 86.45 & 89.98
& 91.13 & 88.70 & \textbf{94.20} & 88.66 & 85.51 & \underline{92.15} \\
Hyp-SimGCD$^{\dagger}$ (ICCV '23/'25)~\cite{gcd3,Liu2025HypCD} & H
& 85.33 & 95.11 & 80.83 & 90.31 & 97.34 & 86.79
& 84.92 & \underline{95.16} & 80.02 & 86.85 & 95.87 & 82.55 \\
SimGCD (ICCV '23)~\cite{gcd3} & E
& 81.80 & 80.38 & 83.11 & 89.70 & 91.13 & 88.27
& 86.41 & 80.65 & 91.93 & 85.97 & 84.05 & 87.77 \\
Hyp-DG$^2$CD-Net (CVPR '25)~\cite{dg2net} & H
& 81.64 & 93.10 & 71.10 & 88.74 & 92.47 & 84.10
& 85.61 & 92.43 & 82.02 & 85.33 & 92.67 & 79.07 \\
Hyp-GCD$^{\dagger}$ (CVPR '22/'25)~\cite{gcd,Liu2025HypCD} & H
& 77.92 & \underline{96.99} & 69.16 & 86.74 & 92.46 & 83.88
& 84.56 & 91.97 & 81.01 & 83.07 & 93.81 & 78.02 \\
GCD (CVPR '22)~\cite{gcd} & E
& 86.05 & 96.45 & 76.49 & 82.70 & 94.64 & 70.75
& 76.65 & 91.23 & 62.70 & 81.80 & 94.11 & 69.98 \\
Hyp-SelEx$^{\dagger}$ (ECCV '24/'25)~\cite{gcd8,Liu2025HypCD} & H
& 83.50 & 81.32 & 85.51 & 75.35 & 84.21 & 66.58
& 80.27 & 89.55 & 71.40 & 79.71 & 78.98 & 77.27 \\
SelEx (ECCV '24)~\cite{gcd8} & E
& 66.66 & 66.18 & 66.99 & 78.64 & 79.50 & 77.79
& 76.63 & 84.48 & 69.13 & 73.98 & 76.72 & 71.30 \\
$k$-means~\cite{arthur2007k} & E
& 76.53 & 81.47 & 74.26 & 77.56 & 84.83 & 73.92
& 65.06 & 69.53 & 63.01 & 73.05 & 78.61 & 70.40 \\
HIDISC (NeurIPS '25)~\cite{rathore2026hidisc} & H
& 68.64 & 80.10 & 58.10 & 49.74 & 95.97 & 35.10
& 57.61 & 85.43 & 31.00 & 58.66 & 87.17 & 41.40 \\
PAL-GCD (AAAI '25)~\cite{wang2025prior} & E
& 37.86 & 63.42 & 26.00 & 20.50 & 33.00 & 13.00
& 27.81 & 47.66 & 18.32 & 28.72 & 48.03 & 19.11 \\
\midrule
$\Delta_{\mathrm{H}}$ &
& \textcolor{green!60!black}{$\uparrow$ 9.03}
& \textcolor{green!60!black}{$\uparrow$ 1.03}
& \textcolor{green!60!black}{$\uparrow$ 7.17}
& \textcolor{green!60!black}{$\uparrow$ 3.97}
& \textcolor{green!60!black}{$\uparrow$ 1.30}
& \textcolor{green!60!black}{$\uparrow$ 5.31}
& \textcolor{green!60!black}{$\uparrow$ 8.17}
& \textcolor{green!60!black}{$\uparrow$ 2.28}
& \textcolor{green!60!black}{$\uparrow$ 10.01}
& \textcolor{green!60!black}{$\uparrow$ 7.29}
& \textcolor{green!60!black}{$\uparrow$ 2.16}
& \textcolor{green!60!black}{$\uparrow$ 9.72} \\
$\Delta_{\mathrm{all}}$ &
& \textcolor{green!60!black}{$\uparrow$ 3.66}
& \textcolor{green!60!black}{$\uparrow$ 1.03}
& \textcolor{green!60!black}{$\uparrow$ 0.42}
& \textcolor{green!60!black}{$\uparrow$ 0.43}
& \textcolor{green!60!black}{$\uparrow$ 0.41}
& \textcolor{red!70!black}{$\downarrow$ 1.08}
& \textcolor{green!60!black}{$\uparrow$ 0.94}
& \textcolor{green!60!black}{$\uparrow$ 1.73}
& \textcolor{red!70!black}{$\downarrow$ 2.17}
& \textcolor{green!60!black}{$\uparrow$ 1.96}
& \textcolor{green!60!black}{$\uparrow$ 1.16}
& \textcolor{green!60!black}{$\uparrow$ 0.12} \\
\bottomrule
\end{tabular}}
\end{table*}
\begin{figure*}[ht]
    \centering
    \includegraphics[width=0.7\linewidth]{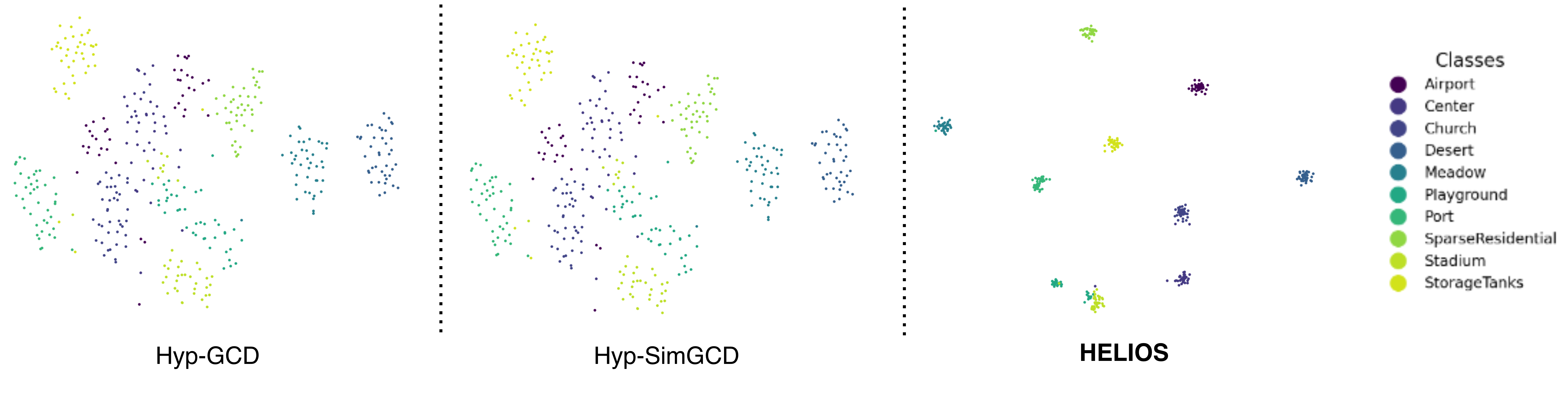}
    \caption{t-SNE visualization of the learned feature representations. In legend upper 5 are known classes ($\mathcal{C}_{old}$), while lower 5 are novel classes ($\mathcal{C}_{new}$). Compared to the overlapping and dispersed representations in the baselines, \ourmodel{} achieves tightly compact and well-separated clusters. This visual distinctness is corroborated by superior quantitative manifold metrics, including a Silhouette score~\cite{rousseeuw1987silhouettes} of 0.4809 and an NMI~\cite{strehl2002cluster} of 94.05\%.}
    \label{fig:tsne_main}
    \vspace{-1em}
\end{figure*}

\section{Experimental Evaluation}
\noindent\textbf{Datasets.} We validate \ourmodel{} on three RS scene classification
benchmarks: AID~\cite{xia2017aid}, NWPU-RESISC45~\cite{cheng2017remote}, and
RSSDIVCS~\cite{li2021robust}. Following the standard GCD protocol~\cite{Liu2025HypCD,gcd},
classes are partitioned into $\mathcal{C}_{\text{old}}$ and $\mathcal{C}_{\text{new}}$
($\mathcal{C}_{\text{old}} \cap \mathcal{C}_{\text{new}} = \emptyset$), with 80\%
of images used for training and 20\% for testing. Of the training images from
$\mathcal{C}_{\text{old}}$, 50\% form the labelled subset $\mathcal{D}_l$ and the
remainder—together with all $\mathcal{C}_{\text{new}}$ training images—form the
unlabelled subset $\mathcal{D}_u$. Dataset statistics are in
the \textbf{Sup. Mat.} 

\noindent \textbf{Implementation Details.}
We adopt a ViT-B/16~\cite{vit} pre-trained with DINO~\cite{dino} as our backbone encoder $f_\theta$, following standard practice in GCD 
literature. All input images are resized to $224 \times 224$ and normalised with ImageNet mean and standard deviation. The $[\text{CLS}]$ token output of dimension $d = 768$ is used as the global image representation, which is subsequently projected into the Poincar\'{e} ball $\mathbb{B}^d_c$~\cite{nickel2017poincare} via an exponential map at the origin.

The model is trained for 200 epochs using the SGD optimiser with an initial learning rate of $0.1$, decayed by a cosine annealing schedule. The batch size is set to 128, composed of an equal mix of labelled samples from $\mathcal{D}_l$ and unlabelled samples from 
$\mathcal{D}_u$. The embedding dimension is $d = 64$ after projection. All experiments are conducted on a single NVIDIA A100 GPU.

\noindent \textbf{Evaluation Protocol.}
At inference, every sample $\mathbf{x} \in \mathcal{D}_u$ is assigned to its predicted category in $\mathcal{C} = \mathcal{C}_{\text{old}} \cup \mathcal{C}_{\text{new}}$ via Hungarian-algorithm-based clustering assignment~\cite{kuhn1955hungarian}. We report clustering accuracy (ACC) separately for \textit{All}, \textit{Old} ($\mathcal{C}_{\text{old}}$), and \textit{New} ($\mathcal{C}_{\text{new}}$) categories, following the standard GCD evaluation protocol~\cite{gcd}.

\subsection{Comparison to the Literature}
Table~\ref{tab:sota_comparison} presents a comprehensive quantitative comparison of \ourmodel{} against state-of-the-art Euclidean and Hyperbolic Generalized Category Discovery (GCD) baselines.

\noindent \textbf{Analysis and explanation.} We benchmark \ourmodel{} against state-of-the-art GCD frameworks across three RS benchmarks (Table~\ref{tab:sota_comparison}), establishing a new state-of-the-art with averages of \textbf{94.14\%} on All and \textbf{92.27\%} on Novel—a \textbf{+9.72\%} absolute gain over the strongest hyperbolic baseline while maintaining \textbf{98.03\%} on Old. The gains are consistent yet informative: on AID, where single-attribute sibling categories collapse under fixed-curvature models, our Busemann anchoring assigns each leaf an independent ideal boundary direction to maintain separation ($\Delta$\textbf{+7.17\%} Novel); on NWPU, where visually unstable categories (\emph{cloud}, \emph{sea ice}) drive pseudo-label-driven baselines to seed spurious clusters, our Evidential gating suppresses low-evidence assignments before they corrupt the learned taxonomy ($\Delta$\textbf{+10.01\%} Novel, the largest margin); and on RSSDIVCS---the deepest benchmark with 69 classes and closely branched leaves---our depth-adaptive curvature allocates manifold capacity precisely where the taxonomy is densest, so accuracy scales with category count rather than degrading under it (\textbf{94.28\%} overall). Across the three RS benchmarks, Euclidean GCD performance stratifies by architectural sophistication—from k-means (73.05\% All) to Lego-GCD (92.18\% All)—yet a seen-versus-novel asymmetry undermines nearly all of them. Strong overall scores merely mask weak discovery, inflated by Old-class accuracy (GCD 94.11\% → 69.98\% New; CMS 96.87\% → 83.85\%); the few methods that lead on discovery do so only by surrendering Old accuracy (RS-GCD, 92.15\% avg New) or fail to transfer entirely (PAL-GCD collapses to 28.72\% All). No baseline of either geometry exceeds $92\%$ on Old and New
simultaneously, whereas \ourmodel{} attains $98.03/92.27$; the Euclidean counterpart in
Sup.~Mat.\ isolates the share attributable to geometry.

\begin{figure*}[ht]
    \centering
    \includegraphics[width=0.85\linewidth]{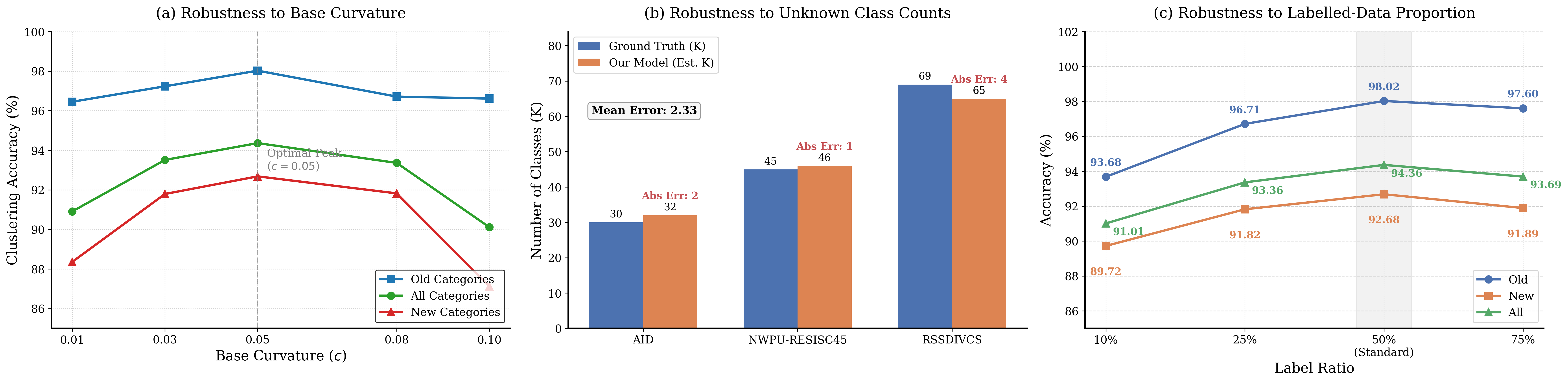} 
    \caption{Ablation studies demonstrating the robustness of our model. \textbf{(a)} Effect of varying the base curvature ($c$) on clustering accuracy, showing an optimal peak at $c=0.05$. \textbf{(b)} Model performance when the true number of classes ($K$) is unknown, demonstrating low absolute error across various datasets. \textbf{(c)} Impact of labelled-data proportion on accuracy across old, new, and all categories, maintaining high performance even at low annotation ratios.} 
    \vspace{-1.0em}
    \label{fig:ablation_studies}
\end{figure*}

Fig.~\ref{fig:tsne_main} shows that, unlike Hyp-GCD and Hyp-SimGCD which suffer severe overlap among novel categories $\mathcal{C}_{\text{new}}$, \ourmodel{} yields compact, well-separated clusters—corroborated by a Silhouette score of 0.4809 and Davies-Bouldin index of 0.9279 versus 0.2209 and 1.8361 for the strongest baseline (NMI~\cite{strehl2002cluster}: 94.05\%, ARI~\cite{hubert1985comparing}: 90.92\%). Where $K$ is unknown, \ourmodel{} estimates the novel class count with a mean absolute error of just 2.33 (Fig.~\ref{fig:ablation_studies}(b)), showing robustness to the taxonomic fragmentation plaguing fixed-curvature baselines.
\begin{table*}[t]
    \centering
    \caption{Comprehensive ablations of model components, hyperparameters, and loss terms on AID. \textbf{(a)} Each component contributes complementary improvements, with the full model achieving the best overall performance. \textbf{(b)} Ablation of regularization weights. $\lambda_{\text{evid}}{=}0.1$ prevents overconfident collapse; $\lambda_{\text{vol}}{=}0.01$ gives the best accuracy (\textbf{94.36\%}), aligning manifold expansion. \textbf{(c)} Ablation of the joint objective, evaluating individual loss terms and the dynamic angle-to-distance annealing schedule ($\lambda$).}
    \vspace{-1.2em}
    \begin{subtable}[b]{0.32\textwidth}
        \centering
        \resizebox{\linewidth}{!}{
        \begin{tabular}{lccc|ccc}
        \multicolumn{7}{c}{\textbf{(a)}} \\
        \toprule
        \textbf{Variant} & \textbf{Busemann} & \textbf{Evidential} & \textbf{Adaptive} & \textbf{All} & \textbf{Old} & \textbf{New} \\
        \midrule
        Baseline (Hyp-GCD) & \xmark & \xmark & \xmark & 77.92 & 96.99 & 69.16 \\
        Busemann           & \cmark & \xmark & \xmark & 85.58 & 96.26 & 80.51 \\
        Evidential         & \xmark & \cmark & \xmark & 85.34 & 97.10 & 79.80 \\
        Adaptive           & \xmark & \xmark & \cmark & 82.10 & 96.50 & 75.40 \\
        Evid. + Adapt.     & \xmark & \cmark & \cmark & 84.55 & 96.78 & 81.68 \\
        Busemann + Evid.   & \cmark & \cmark & \xmark & 91.50 & 97.15 & 88.80 \\
        \midrule
        \rowcolor{gray!12}
        \textbf{\ourmodel{}} & \cmark & \cmark & \cmark & \textbf{94.36} & \textbf{98.02} & \textbf{92.68} \\
        \bottomrule
        \end{tabular}
        }
        \label{tab:component_ablation}
    \end{subtable}\hfill
    %
    \begin{subtable}[b]{0.32\textwidth}
        \centering 
        \resizebox{\linewidth}{!}{
        \begin{tabular}{lcccc|lccc}
        \multicolumn{9}{c}{\textbf{(b)}} \\
        \toprule
        $\lambda_{\text{evid}}$ & \textbf{All} & \textbf{Old} & \textbf{New} && $\lambda_{\text{vol}}$ & \textbf{All} & \textbf{Old} & \textbf{New} \\
        \midrule
        0.0  & 93.43 & 96.03 & 91.69 && 0.0   & 92.49 & 97.03 & 90.40 \\
        0.01 & 93.28 & 97.55 & 91.31 && 0.001 & 93.13 & 96.50 & 91.58 \\
        0.05 & 92.85 & 97.34 & 90.79 && \cellcolor{gray!12}\textbf{0.01} & \cellcolor{gray!12}\textbf{94.36} & \cellcolor{gray!12}\textbf{98.02} & \cellcolor{gray!12}\textbf{92.68} \\
        \rowcolor{gray!12}
        \textbf{0.1} & \textbf{94.36} & \textbf{98.02} & \textbf{92.68} && 0.05  & 93.93 & 96.24 & 92.87 \\
        0.2  & 93.36 & 96.71 & 91.82 && 0.1   & 92.19 & 97.03 & 89.97 \\
        \bottomrule
        \end{tabular}
        }
        \label{tab:ablation_hyperparams}
    \end{subtable}\hfill
    %
    \begin{subtable}[b]{0.33\textwidth} 
        \centering
        \resizebox{\linewidth}{!}{
        \begin{tabular}{lccccc|ccc}
        \multicolumn{9}{c}{\textbf{(c)}} \\
        \toprule
        \textbf{Variant} & $\mathcal{L}_{\text{angle}}$ & $\mathcal{L}_{\text{dist}}$ & \textbf{Anneal} & $\mathcal{L}_{\text{vol}}$ & $\mathcal{L}_{\text{EDL}}$ & \textbf{All} & \textbf{Old} & \textbf{New} \\
        \midrule
        Pure Euclidean  & \cmark & \xmark & \xmark & \xmark & \xmark & 86.05 & 96.45 & 76.49 \\
        Pure Hyperbolic & \xmark & \cmark & \xmark & \xmark & \xmark & 74.15 & 94.10 & 64.20 \\
        Static Mixed    & \cmark & \cmark & \xmark & \xmark & \xmark & 82.30 & 96.15 & 75.37 \\
        \midrule
        Dynamic Base    & \cmark & \cmark & \cmark & \xmark & \xmark & 86.12 & 96.80 & 81.05 \\
        + Vol. Match    & \cmark & \cmark & \cmark & \cmark & \xmark & 88.40 & 96.50 & 84.35 \\
        + Evid. EDL      & \cmark & \cmark & \cmark & \xmark & \cmark & 91.50 & 97.15 & 88.80 \\
        \midrule
        \rowcolor{gray!12}
        \textbf{Full Obj.} & \cmark & \cmark & \cmark & \cmark & \cmark & \textbf{94.36} & \textbf{98.02} & \textbf{92.68} \\
        \bottomrule
        \end{tabular}
        }
        \label{tab:loss_ablation}
    \end{subtable}

    \vspace{0.5em}
    \label{tab:combined_ablations}
\end{table*}

\subsection{Ablation Study and Analysis}
\label{sec:ablation}
All ablations use the AID dataset with DINO-v1 ViT, reporting mean accuracy over
three seeds.

\noindent\textbf{Component-wise Analysis.} Starting from the hyperbolic GCD baseline
(69.16\% Novel), each component yields complementary gains: Busemann anchoring
resolves spatial crowding via independent ideal boundary directions
(\textbf{+11.35\%} Novel), while the Evidential gating filters noisy pseudo-labels via
Dirichlet uncertainty (\textbf{+10.64\%}). These mechanisms act complementarily—combining both leaps to 88.80\% as noise-free clusters gain the
parallel boundary capacity to separate cleanly. Depth-Adaptive Curvature then aligns
manifold volume with the taxonomy's empirical branching factor, unlocking the full
\textbf{92.68\%} Novel and \textbf{94.36\%} overall.

\noindent\textbf{Optimization Objective.} Pure Euclidean training ($\lambda{=}0$)
caps Novel discovery at 76.49\% due to semantic crowding; pure hyperbolic from
initialization ($\lambda{=}1$) collapses to 64.20\% as features are aggressively
warped before semantic groupings solidify. Dynamic annealing bridges both regimes
(81.05\%), after which $\mathcal{L}_{\text{vol}}$ and $\mathcal{L}_{\text{EDL}}$
progressively unlock the full \textbf{92.68\%}.

\noindent\textbf{Base Curvature ($c$).} Performance peaks at $c{=}0.05$
(Fig.~\ref{fig:ablation_studies} (a)): lower values trigger semantic crowding
(88.36\% at $c{=}0.01$) while higher values over-expand the boundary faster than
clusters can populate it (90.11\% at $c{=}0.1$), confirming a geometric sweet spot
that provides just enough initial volume for our adaptive modules to operate.

\noindent\textbf{Evidential Weight ($\lambda_{\text{evid}}$).} A moderate penalty
$\lambda_{\text{evid}}{=}0.1$ is optimal: it prevents the Evidential Head from
collapsing to overconfident distributions while preserving valid topological signals
during hierarchical discovery. Both stronger ($\lambda_{\text{evid}}{=}0.2$: 91.82\%)
and weaker ($\lambda_{\text{evid}}{=}0.0$: 91.69\%) values degrade performance.

\noindent\textbf{Adaptive Curvature Weight ($\lambda_{\text{vol}}$).} Without
volume-matching regularization ($\lambda_{\text{vol}}{=}0$), learnable curvatures
overfit to noisy early-epoch clusters. A moderate $\lambda_{\text{vol}}{=}0.01$
provides the precise inductive bias needed to align manifold expansion with empirical taxonomy branching, achieving optimal performance (Table~\ref{tab:combined_ablations} (b)).

\noindent\textbf{Robustness to Label Scarcity.} Even with only 10\% labelled data,
\ourmodel{} maintains 89.72\% on Novel classes and 91.01\% overall
(Fig.~\ref{fig:ablation_studies} (c)), demonstrating that Busemann InfoNCE leverages
structural priors to group instances without dense supervision. Performance peaks at
50\% labels and marginally degrades at 75\%, consistent with our hypothesis that an
overabundance of $\mathcal{C}_{\text{old}}$ labels induces confirmation bias at the
expense of novel category exploration.

\noindent\textbf{Uncertainty Quality.} Incorrectly clustered samples exhibit mean
uncertainty $u{=}0.78{\pm}0.14$ versus $0.15{\pm}0.04$ for correctly assigned
samples, confirming that the joint certainty matrix $\mathbf{W}$
successfully gates deleterious gradients during contrastive updates.

\section{Conclusions}

We present \ourmodel{}, the first hyperbolic GCD framework for remote sensing, which
resolves semantic crowding in deep geographic taxonomies by embedding representations
in a Poincar\'{e} ball with depth-adaptive curvature. By coupling per-level
volume-matching with evidential Busemann clustering, \ourmodel{} dynamically aligns
manifold capacity with empirical taxonomy branching while gating noisy pseudo-labels—
establishing state-of-the-art performance across AID, NWPU-RESISC45, and RSSDIVCS.
Limitations include computational overhead from multi-level evidential clustering and
sensitivity to base curvature $c$ and $\lambda_{\text{evid}}$ at initialization.
Future work will extend the adaptive hyperbolic formulation to dense open-world RS
tasks such as semantic segmentation in satellite imagery.

\section*{Acknowledgments}
This work was supported by the IITB-HRTI Centre of Excellence (CoE) on Computer Vision, Multimodal AI, and Geo-Intelligence.


{
    \small
    \bibliographystyle{ieeenat_fullname}
    \bibliography{main}
}

\maketitlesupplementary          
\appendix

\section{Supplementary Overview}

This document provides technical details, mathematical derivations, and supplemental experimental analysis to support the \textbf{HELIOS} framework presented in the main paper. Our contributions, as expanded upon in these sections, focus on stabilizing Generalized Category Discovery (GCD) in remote-sensing environments through a synergy of hyperbolic manifold learning and evidential uncertainty estimation.

The content is structured as follows:

\begin{itemize}
    \item \textbf{Implementation \& Baseline Details (Section \ref{sec:supp-baselines}):} Comprehensive configurations for the ViT-B/16 backbone, hyperparameter choices, and a comparative summary of existing GCD and hyperbolic baselines (e.g., HiDisc, Hyp-CD).
    \item \textbf{Loss Function Derivations (Section \ref{sec:supp-loss}):} A component-wise breakdown of our composite objective, detailing the supervised/unsupervised contrastive terms, the geometry-based annealing strategy, and the volume-matching and evidential regularizers.
    \item \textbf{Evidential Deep Learning (Section \ref{sec:supp-edl}):} A deeper look into our use of Dirichlet evidence to gate pseudo-labels, mitigating confirmation bias by suppressing uncertain assignments in early training stages.
    \item \textbf{Hierarchical Category Analysis (Section \ref{sec:supp-similar}):} A visual and conceptual motivation for hierarchical geometry, demonstrating how land-cover primitives form taxonomies (e.g., residential density, water bodies) that are inherently non-Euclidean.
    \item \textbf{Dataset \& Experimental Protocols (Section \ref{sec:supp-data} \& \ref{sec:estimate_k}):} Details on category partitioning, data splits, and our black-box optimization approach for estimating the number of novel categories ($K^\star$) using Brent's method.
    \item \textbf{Visual \& Quantitative Analysis (Section \ref{sec:supp-tsne}):} Extended t-SNE visualizations and clustering quality metrics (NMI, ARI, Silhouette) that validate the superior discriminative capability of HELIOS.
    \item \textbf{Euclidean Ablation Study (Section \ref{sec:euclidean_adaptation}):} A formal definition of our Euclidean counterpart, ensuring a fair comparison to isolate the specific gains contributed by hyperbolic manifold geometry.
\end{itemize}

\section{Baseline Implementation Details}
\label{sec:supp-baselines}
\subsection{Implementation Details}
\label{sec:implementation_details}

Following prior work~\cite{Liu2025HypCD,rathore2026hidisc,atigh2022hyperbolic}, all experiments use the ViT-B/16 backbone~\cite{vit} initialized with self-supervised DINO (v1) weights~\cite{dino}. The three remote-sensing benchmarks (AID~\cite{xia2017aid}, NWPU~\cite{cheng2017remote}, and RSSDIVCS~\cite{li2021robust}) are all treated as generic datasets, for which we fine-tune only the last two transformer blocks (\texttt{grad\_from\_block = 10}) and keep the remainder frozen. Models are trained for 200 epochs with a batch size of
128 using SGD (momentum 0.9, weight decay $5\times10^{-5}$) at an initial learning rate of 0.1 with a cosine-annealed schedule, using two augmented views per image, a temperature of 1.0, a supervised-contrastive weight of 0.35, and a 64-dimensional projection head. For our hyperbolic formulation, the curvature $c$ is set to 0.05 with no feature clipping
($c_r = 0$), and the weight of the hyperbolic objective is ramped linearly from 0 to its maximum value of 1.0 over the full training run (at epoch $e$, $w = e \cdot w_{\max}/200$). We further set the adaptive-curvature and evidential regularization weights to 0.01 and 0.1 respectively, the number of hierarchy levels $L$ determined per dataset by
$L=\lfloor\log_2|\mathcal{C}_{\mathrm{old}}|\rfloor+1$ (4/5/6 for
AID/NWPU-RESISC45/RSSDIVCS; see Sec.~\ref{sec:hierarchy_construction}), and the unsupervised smoothing factor to 1.0.

For fair comparison, every baseline shares the same ViT-B/DINO backbone, labelled/unlabelled class splits, and evaluation protocol as our method, and we retain each method's original published hyperparameters. GCD~\cite{gcd} learns representations through joint supervised and
self-supervised contrastive training and assigns labels via
semi-supervised $k$-means, fine-tuning only the last transformer block. SimGCD~\cite{gcd3}, a parametric baseline, couples a learnable classifier with self-distillation and a mean-entropy regularizer; following its original setting, only the last block is fine-tuned and the mean-entropy weight $\xi$ is fixed to 1.0. SelEx~\cite{gcd8} adds a self-expertise mechanism with hierarchical pseudo-labelling, fine-tuning the last two blocks with the label-smoothing factor $\alpha$ set to 0.1 for these generic datasets.

We additionally compare against two hyperbolic baselines.
HiDisc~\cite{rathore2026hidisc} also builds on a DINO-pretrained ViT-B/16 with only the final block fine-tuned, passing the \texttt{[CLS]} token through a 3-layer MLP head to obtain 32-dimensional embeddings; these are mapped onto the Poincar\'e ball via the exponential map with a learnable curvature
initialized to 0.05, and the model is optimized with a penalized Busemann loss against fixed ideal prototypes (refined through a 1000-step SGD loop) together with a hybrid hyperbolic contrastive loss that combines geodesic distance and tangent-space cosine similarity under a linearly-scheduled weight $\alpha_d$. It is trained for 50 epochs using SGD (learning rate
0.01, momentum 0.9, weight decay $5\times10^{-5}$) with cosine annealing, and the number of clusters $K$ is estimated using Brent's algorithm constrained to $[\,|\mathcal{Y}_s|,\, 1000\,]$. Hyp-CD~\cite{Liu2025HypCD} follows the same ViT-B/DINO setup as its underlying baselines: its Hyp-GCD and Hyp-SimGCD variants fine-tune only the last block while Hyp-SelEx
fine-tunes the last one; the mean-entropy weight $\xi$ is 1.0 for Hyp-SimGCD and the label-smoothing factor $\alpha$ is 0.1 for Hyp-SelEx on generic datasets, with its loss-balancing weight $\alpha_d$ increasing linearly from 0 to $\alpha_d^{\max} = 0.5$ (the generic-dataset value) over training.

\section{Loss Functions: Component-wise Mathematical and Intuitive Details}
\label{sec:supp-loss}
\subsection{Training Objective}
\label{sec:loss}

We optimize the network with a composite objective that combines a
contrastive term -- evaluated jointly in Euclidean (angular) and hyperbolic
geometry -- with two regularizers. Let
$\mathbf{z}_i = g_\phi(f_\theta(x_i))$ denote the projected embedding of
sample $x_i$, $\tau$ a temperature, and $\mathcal{D}_l$, $\mathcal{D}_u$ the
labelled and unlabelled subsets of a mini-batch.

\noindent\textbf{Supervised contrastive term.}
For labelled data we use a supervised contrastive (SupCon) loss that pulls
together embeddings sharing a ground-truth label and pushes apart the rest:
\begin{equation}
\mathcal{L}_{\text{sup}}(s) =
\sum_{i \in \mathcal{D}_l} \frac{-1}{|P(i)|}
\sum_{p \in P(i)}
\log \frac{\exp\!\big(s(\mathbf{z}_i,\mathbf{z}_p)/\tau\big)}
{\sum_{a \in A(i)} \exp\!\big(s(\mathbf{z}_i,\mathbf{z}_a)/\tau\big)},
\end{equation}
where $P(i)$ is the set of positives sharing the label of $i$ and $A(i)$ the
remaining samples. \emph{Intuition:} it imposes a clean, class-consistent
geometry on the portion of the data for which supervision is available.

\noindent\textbf{Unsupervised contrastive term.}
For unlabelled data we use an InfoNCE loss whose positive sets are induced
by the multi-level pseudo-labels from the hierarchical clustering ($L$
levels). Aggregating over levels,
\begin{equation}
\mathcal{L}_{\text{u}}(s) =
\sum_{i \in \mathcal{D}_u} \sum_{\ell=1}^{L}
\frac{-1}{|P^{\ell}(i)|}
\sum_{p \in P^{\ell}(i)}
\log \frac{\exp\!\big(s(\mathbf{z}_i,\mathbf{z}_p)/\tau\big)}
{\sum_{a} \exp\!\big(s(\mathbf{z}_i,\mathbf{z}_a)/\tau\big)},
\end{equation}
where $P^{\ell}(i)$ collects the positives of $i$ under the level-$\ell$
pseudo-labels (at the finest level this reduces to the augmented view of
$i$). \emph{Intuition:} the coarse-to-fine pseudo-labels provide a soft,
hierarchical notion of ``positive'', letting the model discover structure in
$\mathcal{D}_u$ without ground truth.

We denote the combined contrastive loss for a similarity function $s$ as
$\mathcal{L}_{\text{con}}(s) = \mathcal{L}_{\text{sup}}(s) + \mathcal{L}_{\text{u}}(s)$.

\noindent\textbf{Angle-to-distance annealing.}
We instantiate $\mathcal{L}_{\text{con}}$ in two geometries. The
\emph{angle-based} loss uses cosine similarity in the tangent (Euclidean)
space, i.e.\ $c=0$,
\begin{equation}
\mathcal{L}_{\text{angle}} = \mathcal{L}_{\text{con}}(s_{\text{ang}}),
\qquad
s_{\text{ang}}(\mathbf{u},\mathbf{v}) =
\frac{\mathbf{u}^{\!\top}\mathbf{v}}{\|\mathbf{u}\|\,\|\mathbf{v}\|},
\end{equation}
while the \emph{distance-based} loss operates on the Poincar\'e ball of
curvature $c>0$ via the (negative) geodesic distance,
\begin{equation}
\begin{aligned}
\mathcal{L}_{\text{dist}} = \mathcal{L}_{\text{con}}(s_{\text{dist}}), \\
s_{\text{dist}}(\mathbf{u},\mathbf{v}) = -\,d_c(\mathbf{u},\mathbf{v}), \\
d_c(\mathbf{u},\mathbf{v}) = \frac{2}{\sqrt{c}}
\tanh^{-1}\!\big(\sqrt{c}\,\| -\mathbf{u} \oplus_c \mathbf{v}\|\big),
\end{aligned}
\end{equation}
with $\oplus_c$ the M\"obius addition. A scheduling parameter
$\lambda \in [0,1]$, increased linearly from $0$ to $1$ over training
(epoch $e$ of $E$: $\lambda = e/E$), smoothly transfers weight from the
angular to the hyperbolic objective. \emph{Intuition:} angular similarity is
numerically stable and well-conditioned early on, so the model first
organizes features on the sphere; as $\lambda$ grows, the objective migrates
into hyperbolic space, whose geometry better accommodates the latent
hierarchy.

\noindent\textbf{Volume-matching regularizer.}
$\mathcal{L}_{\text{vol}}$ ties each level's curvature to the geometry of the
discovered hierarchy. In $d$-dimensional hyperbolic space of curvature $-c$,
ball volume grows as $e^{(d-1)\sqrt{c}\,r}$, so log-volume expansion across a
radial gap $\Delta r$ is proportional to $\sqrt{c}\,\Delta r$ at leading order,
with $(d-1)$ absorbed into the learned scale of $\Delta r_\ell$. Matching this
to the log-merge ratio $\log\beta_\ell$ gives
\begin{equation}
\mathcal{L}_{\text{vol}} = \sum_{\ell=0}^{L-1}
\big(\sqrt{c_\ell}\,\Delta r_\ell - \log\beta_\ell\big)^2 ,
\end{equation}
where $\Delta r_\ell$ is the EMA-tracked mean geodesic gap between the cluster
radii of levels $\ell$ and $\ell+1$. \emph{Intuition:} levels whose clusters
merge more aggressively, or which sit closer together radially, are given more
curvature so the manifold supplies the volume that merge structure demands.
Per-level values are reported in Tab.~\ref{tab:curvature_verification}.

\noindent\textbf{Evidential Deep Learning (EDL) objective.}
Treating the Evidential Head output as the concentration parameters
$\boldsymbol{\alpha}$ of a Dirichlet distribution, we optimize the standard EDL objective~\cite{evidential1}. This combines a Bayes-risk fitting term to increase evidence for the correct class with a KL divergence penalty to suppress misleading evidence:
\begin{equation}
\begin{aligned}
\mathcal{L}_{\text{EDL}}
={}& \sum_{k=1}^{K}
\left[
\left(y_k-\frac{\alpha_k}{S}\right)^2
+ \frac{\alpha_k(S-\alpha_k)}
{S^2(S+1)}
\right] \\
&\quad + \lambda_{\text{KL}}\,
\mathrm{KL}\!\Big(
\mathrm{Dir}(\tilde{\boldsymbol{\alpha}})
\,\big\|\,
\mathrm{Dir}(\mathbf{1})
\Big).
\end{aligned}
\label{eq:lkl_sup}
\end{equation}
where $S = \sum_k \alpha_k$, $\lambda_{\text{KL}}$ is an annealing factor, $\mathbf{y}$ is the one-hot ground-truth (or pseudo-) label, and $\tilde{\boldsymbol{\alpha}} = \mathbf{y} + (1-\mathbf{y}) \odot \boldsymbol{\alpha}$ masks out the target class. \emph{Intuition:} the fitting term encourages evidence for the correct assignment, while removing the evidence on the true class in the KL term and pulling the remainder toward uniform forces the model to be confident only when justified. This yields calibrated uncertainty that is valuable when novel categories appear.

\noindent\textbf{Total objective.}
The final loss is a weighted sum of the annealed contrastive objective, the volume matching term, and the evidential objective:
\begin{equation}
\begin{aligned}   
\mathcal{L}_{\text{total}} =
\underbrace{(1-\lambda)\,\mathcal{L}_{\text{angle}}
+ \lambda\,\mathcal{L}_{\text{dist}}}_{\text{angle-to-distance contrastive}}
+ \underbrace{\lambda_{\text{vol}}\,\mathcal{L}_{\text{vol}}}_{\text{volume matching}} \\
+ \underbrace{\lambda_{\text{evid}}\,\mathcal{L}_{\text{EDL}}}_{\text{evidential objective}},
\end{aligned}
\end{equation}
where $\lambda_{\text{vol}}$ and $\lambda_{\text{evid}}$ control the strength of the volume matching and evidential terms, respectively. We fix $\lambda_{\text{vol}}{=}0.01$ and $\lambda_{\text{evid}}{=}0.1$ for \emph{all} datasets, without per-dataset tuning. Both were selected by a coarse grid search (Table 2(b)): performance is robust to $\lambda_{\text{vol}}$, varying by under ${\sim}1\%$ across an order of magnitude around the optimum, whereas $\lambda_{\text{evid}}$ exhibits a clear optimum at $0.1$ and degrades when the evidential penalty is removed ($\lambda_{\text{evid}}{=}0$) or made too aggressive ($\lambda_{\text{evid}}{=}0.5$). That the same two values transfer across all benchmarks without retuning indicates the model is not delicately dependent on either weight.

\section{Evidential Deep Learning: Background and Its Role in \ourmodel{}}
\label{sec:supp-edl}
\subsection{Evidential Gating of Pseudo-Labels}
\label{sec:edl}

Pseudo-labels assigned to unlabelled data in generalized category discovery are inevitably noisy, and treating every assignment with equal confidence invites confirmation bias: the model overfits to incorrect assignments and its representations degrade. \ourmodel{} counters this with Evidential Deep Learning (EDL)~\cite{evidential1}, which yields an instance-level uncertainty
estimate in a single forward pass and uses it to \emph{gate} the
contribution of each pseudo-label to the training objective.

\noindent\textbf{Subjective logic and Dirichlet evidence.}
Rather than emitting a point-estimate probability vector like a softmax classifier, an auxiliary evidential head outputs a non-negative evidence vector $\mathbf{e} = (e_1,\dots,e_K)$ over the $K$ classes. Following subjective logic~\cite{josang2001logic}, this evidence parameterizes a Dirichlet distribution with concentration $\alpha_k = e_k + 1$, i.e.\ a distribution
over class-probability distributions. The Dirichlet strength together with the per-class belief and the uncertainty (vacuity) mass are
\begin{equation}
S = \sum_{k=1}^{K} \alpha_k,
\qquad
b_k = \frac{\alpha_k - 1}{S},
\qquad
u = \frac{K}{S},
\end{equation}
with $\sum_k b_k + u = 1$. Vacuity $u$ explicitly captures the
``I-don't-know'' state: when little evidence has been gathered, $S \to K$ and $u \to 1$; as evidence accumulates, $S$ grows and $u$ shrinks. We define the per-sample \emph{certainty} as $C = 1 - u$.

\noindent\textbf{The certainty gate.}
For a mini-batch of $B$ samples, we collect the certainties into a vector
$\bm{\kappa} = [\kappa_1,\dots,\kappa_B]^\top$ and form a joint certainty matrix
\begin{equation}
\mathbf{W} = \bm{\kappa}\,\bm{\kappa}^\top,
\qquad
W_{ij} = \kappa_i \kappa_j,
\end{equation}
whose entry $W_{ij}$ measures the shared reliability of the pair $(i,j)$. This matrix re-weights the pairwise terms of the contrastive objective ($\mathcal{L}_{\text{angle}}$ and $\mathcal{L}_{\text{dist}}$): if either sample is uncertain, $W_{ij}$ is small and the gate effectively closes, down-weighting that pair; if both are well-supported, the pair is
emphasized. Concisely, low evidence $\Rightarrow$ high $u$ $\Rightarrow$ low $\kappa$ $\Rightarrow$ the pair's loss signal is suppressed, and the converse holds for high evidence.

\noindent\textbf{Effect on training.}
Because uncertain pseudo-labels contribute weak gradients, \ourmodel{} relies on reliable, well-supported clusters during the early, error-prone stages of discovery and discounts ambiguous assignments that would otherwise trigger representational collapse. The evidential head is itself trained with the complete EDL objective $\mathcal{L}_{\text{EDL}}$ of Eq.~\eqref{eq:lkl_sup}, which combines a Bayes-risk fitting term (to increase evidence for the correct assignment) with a KL regularizer (to suppress misleading evidence). This ensures the head avoids both under- and over-confidence, keeping the resulting uncertainties properly calibrated. This gating is particularly valuable in fine-grained remote sensing, where high inter-class similarity makes early clustering errors common.

\section{Visually Similar Scene Categories and the Need for Hierarchical Geometry}
\label{sec:supp-similar}
\begin{figure*}[ht]
  \centering
  \includegraphics[width=\textwidth]{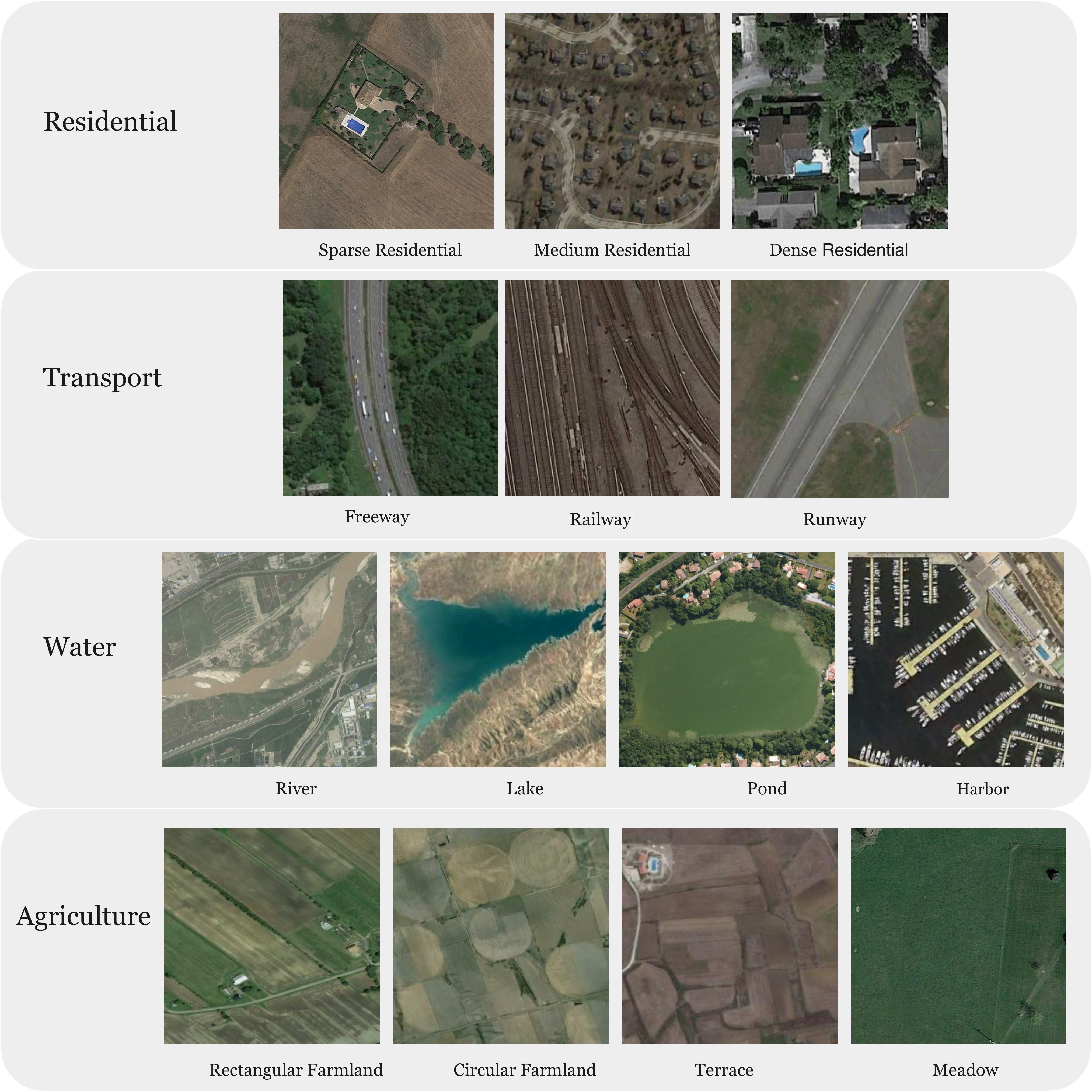}
  \caption{Visually similar scene categories across AID, NWPU-RESISC45, and
  RSSDIVCS. Each row groups categories that share the same land-cover
  primitives and are easily confused (e.g.\ sparse/medium/dense residential;
  freeway/runway/railway; river/lake/pond), motivating an embedding geometry
  able to represent their underlying coarse-to-fine hierarchy.}
  \label{fig:similar_scenes}
\end{figure*}

Remote-sensing scene categories are notoriously hard to separate because they are assembled from the same underlying land-cover primitives -- buildings, roads, vegetation, bare soil, and water -- recombined in only slightly different proportions. As a consequence, semantically distinct
categories are frequently near-indistinguishable in appearance. The clearest case is residential land use, where the \emph{sparse}, \emph{medium}, and \emph{dense residential} classes contain identical primitives and differ only in the density of structures. The same effect recurs throughout our
benchmarks: transport corridors such as \emph{freeway}, \emph{runway}, and \emph{railway} appear as near-identical linear strips; water scenes such as \emph{river}, \emph{lake}, \emph{pond}, and \emph{harbor} overlap heavily; and agricultural classes such as \emph{rectangular} and \emph{circular farmland}, \emph{terrace}, and \emph{meadow} are routinely conflated.
Figure~\ref{fig:similar_scenes} shows representative images of such groups drawn from AID, NWPU-RESISC45, and RSSDIVCS; adjacent columns are \emph{different} categories despite their visual near-equivalence.
This high inter-class similarity is exactly what makes the benchmarks challenging, and it is an explicit design property of datasets such as NWPU-RESISC45~\cite{cheng2017remote}. A fully-supervised classifier can still lean on labels to resolve these subtle distinctions, but the difficulty is amplified sharply in generalized category discovery, where the categories of interest are unlabelled and must be recovered by the model itself. With no supervision to pull look-alike classes apart, fine-grained groups tend to collapse into a single cluster, and the pseudo-labels generated in the early stages of training are correspondingly noisy -- the very failure mode that motivates
the evidential gating introduced in Sec.~\ref{sec:edl}.

Crucially, these confusions are not arbitrary; they are \emph{structured}. The categories form a natural coarse-to-fine taxonomy: a generic ``residential'' concept that specialises into sparse, medium, and dense variants; a ``water body'' concept that branches into river, lake, and pond; a ``transport'' concept that splits into road, rail, and runway. Embedding such a hierarchy in flat Euclidean space is inherently lossy, because the number of distinct fine-grained categories grows far faster than the volume available around any parent prototype. Hyperbolic space, whose volume expands
exponentially with radius, embeds tree-like structure with low distortion:
coarse parent concepts can reside near the origin while their increasingly specific children fan out toward the boundary. This correspondence between the latent taxonomy of scene categories and the geometry of the embedding space is the central motivation for the hierarchy-aware hyperbolic
formulation we develop next.
\section{Additional Dataset Details}
\label{sec:supp-data}
\paragraph{Old/new category splits.}
We detail how the `Old' ($\mathcal{C}_{\text{old}}$) and `New'
($\mathcal{C}_{\text{new}}$) categories are constituted for each dataset.
As the remote sensing benchmarks we use do not provide a canonical
old/new partition, we randomly sample $50\%$ of the classes as
$\mathcal{C}_{\text{old}}$ and keep the rest as $\mathcal{C}_{\text{new}}$,
with the exception of NWPU-RESISC45, for which $25$ classes are used as
`Old'. 
The partition is drawn once with a fixed random seed
$1$, and the exact splits are released with our code. Following the image-level protocol described in the main paper, for each dataset $80\%$ of the images are used for training and $20\%$ for testing; $50\%$ of the training images belonging to $\mathcal{C}_{\text{old}}$ then form the labelled subset $\mathcal{D}_l$, and the remaining training images constitute the unlabelled subset $\mathcal{D}_u$, whose ground-truth labels
may belong to either $\mathcal{C}_{\text{old}}$ or $\mathcal{C}_{\text{new}}$. Dataset statistics are summarised in Tab.~\ref{tab:dataset_stats}.
\begin{table}[ht]
\centering
\caption{Number of classes and images for three datasets.}
\label{tab:dataset_stats}
\resizebox{\columnwidth}{!}{%
\begin{tabular}{lcccccc}
\toprule
\multirow{2}{*}{\textbf{Dataset}} & \multicolumn{2}{c}{\textbf{Labelled $\mathcal{D}_l$}} & \multicolumn{2}{c}{\textbf{Unlabelled $\mathcal{D}_u$}} & \multicolumn{2}{c}{\textbf{Test}} \\
\cmidrule(lr){2-3} \cmidrule(lr){4-5} \cmidrule(lr){6-7}
 & \textbf{\#Images} & \textbf{\#Classes} & \textbf{\#Images} & \textbf{\#Classes} & \textbf{\#Images} & \textbf{\#Classes} \\
\midrule
AID           & 2,000  & 15 & 6,000  & 30 & 2,000  & 30 \\
NWPU-RESISC45 & 7,000  & 25 & 18,200 & 45 & 6,300  & 45 \\
RSSDIVCS      & 11,200 & 35 & 33,600 & 69 & 11,200 & 69 \\
\bottomrule
\end{tabular}%
}
\end{table}

\subsection{Hierarchy Construction and Level Indexing}
\label{sec:hierarchy_construction}

Level indices run fine-to-coarse. Level $\ell = 0$ is the finest partition, with
$K^{(0)} = |\mathcal{C}_{\mathrm{old}}| + |\mathcal{C}_{\mathrm{new}}|$ clusters
obtained by semi-supervised $K$-Means with labelled samples constrained to
their ground-truth classes. Level $\ell+1$ is formed by halving both counts,
\[
K^{(\ell+1)} = \left\lfloor \frac{K^{(\ell)}}{2} \right\rfloor,
\]
clustering the level-$\ell$ known-class prototypes to induce coarse labels for
the labelled partition, and re-running constrained $K$-Means at
$K^{(\ell+1)}$. The recursion stops when the known-class count reaches one, so
depth is dataset-determined:
\[
L = \left\lfloor \log_2 |\mathcal{C}_{\mathrm{old}}| \right\rfloor + 1,
\]
i.e., $L=4$ (AID), $5$ (NWPU-RESISC45), and $6$ (RSSDIVCS). No per-level
cluster count is supplied to the model; only
$K = |\mathcal{C}_{\mathrm{old}}| + |\mathcal{C}_{\mathrm{new}}|$ is assumed,
per the standard GCD protocol~\cite{gcd}.

Consequently, $K_\ell > K_{\ell+1}$, and
\[
\beta_\ell = \frac{K_\ell}{K_{\ell+1}} > 1
\]
in Eq.~8 of the main paper is the child-to-parent fan-out, giving
$\log \beta_\ell > 0$ and a well-posed objective.

Two clarifications. First, $\ell$ indexes taxonomy level, not radial position:
coarse concepts sit near the origin and fine ones near the boundary, so radius
decreases as $\ell$ increases. ``Depth-adaptive'' refers to assigning a
separate curvature per level, not to a monotone relation between $\ell$ and
radius. Second, because levels are formed by halving, $\beta_\ell$ remains near two
($2.00$--$2.33$ on AID, Tab.~\ref{tab:curvature_verification}), with variation
arising from integer rounding of odd cluster counts rather than from large
differences in taxonomic fan-out. The inter-level radial gaps $\Delta r_\ell$
vary over a comparable range ($2.61$--$3.14$), so both factors contribute to
the learned curvatures, which span $0.047$--$0.102$. The ordering follows
$\beta_\ell$ monotonically: the level with the largest fan-out ($\ell=2$)
receives the highest curvature. We therefore claim only that $\mathcal{L}_{\text{vol}}$
calibrates per-level curvature to the joint fan-out/radial-gap statistics of
the discovered hierarchy, not that fan-out alone drives it.

\section{Background on Hyperbolic Space}
\label{sec:supp-hyperbolic}
\paragraph{Motivation.}
Hyperbolic space is a Riemannian manifold of constant \emph{negative} curvature. Its defining property is that volume grows exponentially with radius, in contrast to the polynomial growth of Euclidean space. Because the number of nodes in a tree also grows exponentially with depth, hyperbolic space can embed hierarchical and tree-structured data with arbitrarily low distortion, whereas Euclidean space cannot do so without incurring large error ~\cite{nickel2017poincare,sarkar2011low}. This makes it a suitable geometry for visual category discovery, where semantic categories are naturally organised into coarse-to-fine hierarchies.
 
\paragraph{The Poincar\'{e} ball model.}
We adopt the Poincar\'{e} ball model. For a curvature parameter $c \ge 0$, the ball of constant curvature $-c$ is
\begin{equation}
  \mathbb{B}^d_c = \{\, \mathbf{x} \in \mathbb{R}^d : c\,\|\mathbf{x}\|^2 < 1 \,\},
\end{equation}
equipped with the Riemannian metric $g^c_{\mathbf{x}} = (\lambda^c_{\mathbf{x}})^2\, g^E$, where $g^E$ is the
Euclidean metric and
\begin{equation}
  \lambda^c_{\mathbf{x}} = \frac{2}{1 - c\,\|\mathbf{x}\|^2}
\end{equation}
is the conformal factor. The parameter $c$ controls how sharply the space curves: as $c \to 0$ the ball flattens and recovers Euclidean geometry, while larger $c$ yields stronger curvature and packs more volume near the boundary $\partial\mathbb{B}^d_c$.
 
\paragraph{Distance.}
Distances follow the gyrovector formalism ~\cite{ganea2018hyperbolic}. With the M\"{o}bius addition
\begin{equation}
  \mathbf{x} \oplus_c \mathbf{y} =
  \frac{(1 + 2c\langle \mathbf{x},\mathbf{y}\rangle + c\|\mathbf{y}\|^2)\,\mathbf{x}
        + (1 - c\|\mathbf{x}\|^2)\,\mathbf{y}}
       {1 + 2c\langle \mathbf{x},\mathbf{y}\rangle + c^2\|\mathbf{x}\|^2\|\mathbf{y}\|^2},
\end{equation}
the geodesic distance between $\mathbf{x},\mathbf{y} \in \mathbb{B}^d_c$ is
\begin{equation}
  d_c(\mathbf{x},\mathbf{y}) =
  \frac{2}{\sqrt{c}}\,
  \tanh^{-1}\!\big(\sqrt{c}\,\|{-\mathbf{x}} \oplus_c \mathbf{y}\|\big).
\end{equation}
Unlike the Euclidean norm, $d_c$ grows rapidly as either point approaches the boundary, so points near $\partial\mathbb{B}^d_c$ are effectively far apart even when close in ambient coordinates.
 
\paragraph{Exponential and logarithmic maps.}
The exponential map projects a tangent vector
$\mathbf{v} \in T_{\mathbf{x}}\mathbb{B}^d_c$ onto the manifold, and the logarithmic map is its inverse:
\begin{align}
  \exp^c_{\mathbf{x}}(\mathbf{v}) &=
  \mathbf{x} \oplus_c \!\left(
    \tanh\!\Big(\sqrt{c}\,\tfrac{\lambda^c_{\mathbf{x}}\|\mathbf{v}\|}{2}\Big)
    \frac{\mathbf{v}}{\sqrt{c}\,\|\mathbf{v}\|}
  \right), \\[2pt]
  \log^c_{\mathbf{x}}(\mathbf{y}) &=
  \frac{2}{\sqrt{c}\,\lambda^c_{\mathbf{x}}}\,
  \tanh^{-1}\!\big(\sqrt{c}\,\|{-\mathbf{x}} \oplus_c \mathbf{y}\|\big)
  \frac{-\mathbf{x} \oplus_c \mathbf{y}}{\|{-\mathbf{x}} \oplus_c \mathbf{y}\|}.
\end{align}
In practice we project Euclidean encoder features into the ball through the exponential map at the origin, which simplifies to
\begin{equation}
  \exp^c_{\mathbf{0}}(\mathbf{v}) =
  \tanh\!\big(\sqrt{c}\,\|\mathbf{v}\|\big)\,
  \frac{\mathbf{v}}{\sqrt{c}\,\|\mathbf{v}\|}.
\end{equation}
\begin{equation}
  \log^c_{\mathbf{0}}(\mathbf{y}) =
  \frac{1}{\sqrt{c}}\,
  \tanh^{-1}\!\big(\sqrt{c}\,\|\mathbf{y}\|\big)\,
  \frac{\mathbf{y}}{\|\mathbf{y}\|}.
\end{equation}
 
\paragraph{Norm as uncertainty.}
A useful consequence of this geometry is that the hyperbolic norm $\|\mathbf{x}\|$ encodes a notion of certainty: embeddings near the origin correspond to abstract or ambiguous samples, while embeddings near the boundary correspond to specific, confidently placed
ones~\cite{khrulkov2020hyperbolic,atigh2022hyperbolic}. This property couples naturally with uncertainty estimation, since low-norm points can be treated as less reliable during representation learning.
 
\paragraph{Ideal prototypes and Busemann alignment.}
Categories can be represented by \emph{ideal prototypes}
Alignment to such a prototype is measured by the Busemann function ~\cite{ghadimi2021hyperbolic}, which for $c=1$ takes the form
\begin{equation}
  B_{\mathbf{p}}(\mathbf{x}) =
  \log \frac{\|\mathbf{p} - \mathbf{x}\|^2}{1 - \|\mathbf{x}\|^2}.
\end{equation}
Driving a sample towards an ideal prototype pushes it outward along a geodesic to the boundary, so known categories can be anchored near the edge of the ball while the interior is reserved for less certain, potentially novel samples. This is the mechanism HELIOS builds on through its Busemann InfoNCE objective.
 
\paragraph{Hyperbolic geometry for category discovery.}
These ingredients have recently been applied to generalized category discovery. HypCD performs hyperbolic representation learning on the
Poincar\'{e} ball for GCD~\cite{Liu2025HypCD}, and HIDISC uses penalized Busemann alignment to anchor known classes at the boundary while reserving the interior for unknowns in the domain-generalized setting~\cite{rathore2026hidisc}; a broader account of hyperbolic learning in vision is given by~\cite{mettes2024hyperbolic}. HELIOS follows this line, combining a hyperbolic
Busemann objective with evidential uncertainty estimation, as detailed in the main paper.

\section{Estimating the Number of Novel Categories}
\label{sec:estimate_k}

In Generalized Category Discovery (GCD), the total number of semantic categories $K$ is \emph{not} known prior to deployment: only a subset of classes $\mathcal{C}_{\mathrm{old}}$ is labelled, while novel categories $\mathcal{C}_{\mathrm{new}}$ must be discovered from unlabelled data. Following the semi-supervised estimation conventions established in \cite{gcd}, we estimate $K$ directly from the learned hyperbolic representation of \ourmodel{} prior to final clustering, leveraging only the weak supervision available from the labelled training subset.
\begin{algorithm}[ht]
\caption{Estimating the number of novel categories $K^\star$ in HELIOS}
\label{alg:estimate_k}
\begin{algorithmic}[1]
\REQUIRE Optimal checkpoint $\theta^\star$; training set $\mathcal{D}$; bounds $K_{\min}, K_{\max}$
\STATE Extract and cache hyperbolic embeddings $\{\mathbf{h}_i\} \in \mathbb{H}^{c, d}$ via Eq.~\eqref{eq:feat_extract}
\STATE Initialize best score $s^\star \leftarrow 0$, best count $K^\star \leftarrow K_{\min}$
\FOR{each candidate $K \in [K_{\min}, K_{\max}]$ probed by Brent's search}
    \STATE Run Busemann-distance $K$-Means on $\{\mathbf{h}_i\}$ to obtain assignments $\{\hat{z}_i\}$
    \STATE Compute $\mathcal{A}_\ell(K)$ via Eq.~\eqref{eq:labelled_acc_k} utilizing only the labelled subset $\mathcal{D}_\ell$
    \IF{$\mathcal{A}_\ell(K) > s^\star$}
        \STATE $s^\star \leftarrow \mathcal{A}_\ell(K)$; \quad $K^\star \leftarrow K$
    \ENDIF
\ENDFOR
\RETURN $K^\star$
\end{algorithmic}
\end{algorithm}
\paragraph{Feature Extraction.}
Let $\theta^\star$ denote the optimal training checkpoint obtained after training \ourmodel{}. For each training image $\mathbf{x}_i$ (both labelled and unlabelled), we extract the depth-adaptive hyperbolic embedding:
\begin{equation}
    \mathbf{h}_i = \phi_{\theta^\star}(\mathbf{x}_i) \in \mathbb{H}^{c, d}.
    \label{eq:feat_extract}
\end{equation}
where $\mathbb{H}^{c, d}$ denotes the $d$-dimensional hyperbolic manifold with curvature $c$. These features are cached offline to ensure the cluster-count search does not require repeated forward passes. All subsequent steps operate exclusively within this fixed non-Euclidean space, fully exploiting the hierarchical geometry induced by \ourmodel{}.

\paragraph{Search Objective.}
For each candidate cluster count $K \in [K_{\min}, K_{\max}]$, we partition the training embeddings $\{\mathbf{h}_i\}_{i=1}^{N}$ using Busemann-distance $K$-Means. Let $\hat{z}_i \in \{1,\ldots,K\}$ denote the cluster assignment of sample $i$, and let $\mathcal{D}_\ell \subset \{1,\ldots,N\}$ index the labelled subset with ground-truth tags $y_i$. Because unsupervised cluster indices are arbitrarily assigned, we measure alignment via \emph{Hungarian-matched clustering accuracy} evaluated strictly on the labelled points:
\begin{equation}
    \mathcal{A}_\ell(K) = \max_{\sigma \in \mathfrak{S}_K} \;\frac{1}{|\mathcal{D}_\ell|} \sum_{i \in \mathcal{D}_\ell} \mathbb{1}\!\left[\,\sigma(\hat{z}_i) = y_i\,\right],
    \label{eq:labelled_acc_k}
\end{equation}
where $\mathfrak{S}_K$ is the set of all possible permutations over the cluster indices. Intuitively, $\mathcal{A}_\ell(K)$ quantifies how accurately a $K$-way partition explains the known class structure: if $K$ is too small, distinct classes are merged and accuracy drops; if $K$ is too large, clusters artificially fragment. Unlabelled images participate in fitting the Busemann $K$-Means centroids but are \emph{not} used to score the candidate $K$, rigidly preserving the semi-supervised discovery setting.

\paragraph{Optimization over $K$.}
We restrict the search space to:
\begin{equation}
    K_{\min} = |\mathcal{C}_{\mathrm{old}}|,
    \qquad
    K_{\max} = 50 \quad \text{(e.g., AID)},
    \label{eq:k_bounds}
\end{equation}
establishing that at least as many clusters as known classes must exist. The estimated optimal cluster count is thus:
\begin{equation}
    K^\star = \arg\max_{K \in [K_{\min}, K_{\max}]} \;\mathcal{A}_\ell(K).
    \label{eq:k_star}
\end{equation}
Because evaluating $\mathcal{A}_\ell(K)$ requires re-running the clustering algorithm for each probe value, the objective functions as a black-box. We minimize $-\mathcal{A}_\ell(K)$ utilizing bounded one-dimensional search (Brent's method~\cite{brent1973}). At each probe, we concurrently record Normalized Mutual Information (NMI) and Adjusted Rand Index (ARI) on both subsets for auxiliary analysis; however, only $\mathcal{A}_\ell$ dictates the selection of $K^\star$.

\noindent\textbf{Operating without a known $K$.} The standard GCD
protocol~\cite{gcd} assumes $K$ is given at training time, which no deployment
satisfies. We therefore substitute the Brent estimate $\hat{K}$
(Supp.~\ref{sec:estimate_k}) for $K_{\mathrm{gt}}$ throughout \emph{both} training and
evaluation. \ourmodel{} recovers $K$ to within $2.33$ categories on average, against
$3.67$/$7.33$ for the hyperbolic baselines under the same search, and All accuracy
falls by at most $1.37$ points
(Tab.~\ref{tab:supp_k_estimation_comparison})---the method does not depend on an
oracle count. The largest drop occurs on NWPU ($-1.37$ All), where estimating $\hat{K}$ costs Novel ($-2.11$) far more than Old ($-0.06$), reflecting minor cluster re-allocation rather than catastrophic degradation.

\begin{table*}[ht]
\centering
\caption{\textbf{Operating without a known category count.} Top: estimated category
count $\hat{K}$ per benchmark (absolute error in parentheses), all obtained with the
identical Brent search of Supp.~\ref{sec:estimate_k}. Bottom: \ourmodel{} clustering
accuracy (All / Old / New \%) with ground-truth $K_{\mathrm{gt}}$ vs.\ estimated
$\hat{K}$ substituted throughout \emph{training and evaluation}.}
\label{tab:supp_k_estimation_comparison}
\small
\begin{tabular}{l c c c c}
\toprule
\textbf{Setting / Method} & \textbf{AID} ($K_{\mathrm{gt}}{=}30$) & \textbf{NWPU} ($K_{\mathrm{gt}}{=}45$) & \textbf{RSSDIVCS} ($K_{\mathrm{gt}}{=}69$) & \textbf{MAE} ($\downarrow$) \\
\midrule
\multicolumn{5}{l}{\textit{Estimated Category Count ($\hat{K}$)}} \\
Hyp-GCD            & 38 (8) & 52 (7) & 76 (7) & 7.33 \\
Hyp-SimGCD         & 34 (4) & 42 (3) & 73 (4) & 3.67 \\
\textbf{\ourmodel{} (Ours)} & \textbf{32} (2) & \textbf{46} (1) & \textbf{65} (4) & \textbf{2.33} \\
\midrule
\multicolumn{5}{l}{\textit{\ourmodel{} Clustering Accuracy (All / Old / New \%)}} \\
With $K_{\mathrm{gt}}$ & 94.36 / 98.02 / 92.68 & 93.78 / 97.44 / 92.03 & 94.28 / 98.64 / 92.10 & --- \\
With $\hat{K}$         & 93.92 / 97.98 / 91.89 & 92.41 / 97.38 / 89.92 & 94.01 / 98.59 / 91.72 & --- \\
\bottomrule
\end{tabular}
\end{table*}

\paragraph{Implementation Details.}
The search is executed on the \emph{training split} utilizing identical labelled ratios and random seeds as the primary model training (e.g., a 50\% partition on AID). Feature extraction and $K$-estimation share identical data splits to prevent cache mismatch. Once $K^\star$ is determined, it defines the target cardinality for \ourmodel{}'s final semi-supervised clustering phase. Where the true category count $K_{\mathrm{gt}} = |\mathcal{C}_{\mathrm{old}}| + |\mathcal{C}_{\mathrm{new}}|$ is known for benchmarking (e.g., AID where $K_{\mathrm{gt}} = 30$), we report the absolute deviation $|K^\star - K_{\mathrm{gt}}|$ to validate robustness; the estimation algorithm itself remains strictly blind to $|\mathcal{C}_{\mathrm{new}}|$.

\section{Additional t-SNE Visualizations}
\label{sec:supp-tsne}

\subsection{Qualitative Analysis}
\label{subsec:qualitative_supple}
\begin{figure*}[t]
    \centering
    \begin{subfigure}[b]{0.49\textwidth}
        \centering
        \includegraphics[width=\textwidth]{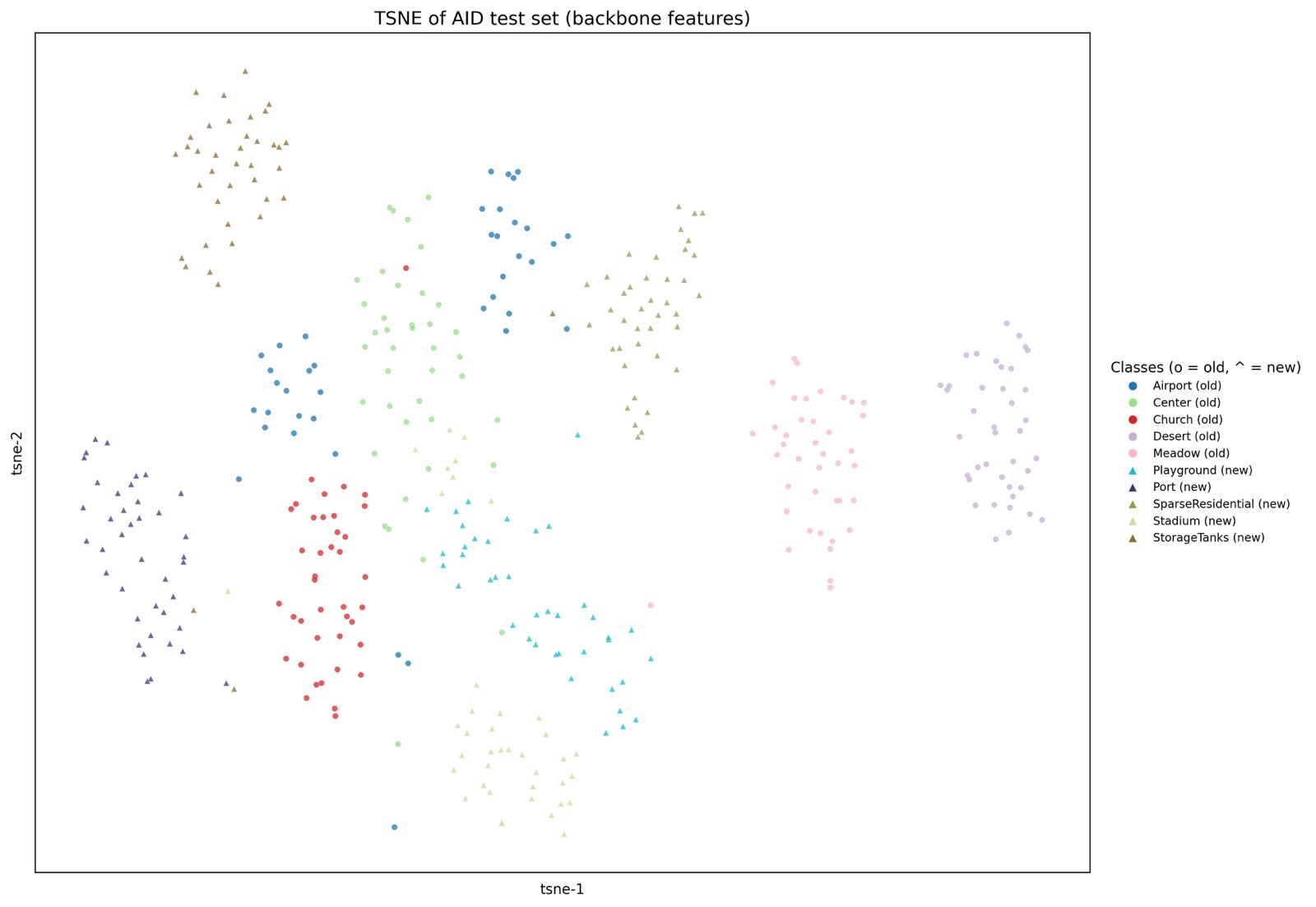}
        \caption{Baseline / Raw Backbone Features}
        \label{fig:tsne_baseline}
    \end{subfigure}
    \hfill
    \begin{subfigure}[b]{0.49\textwidth}
        \centering
        \includegraphics[width=\textwidth]{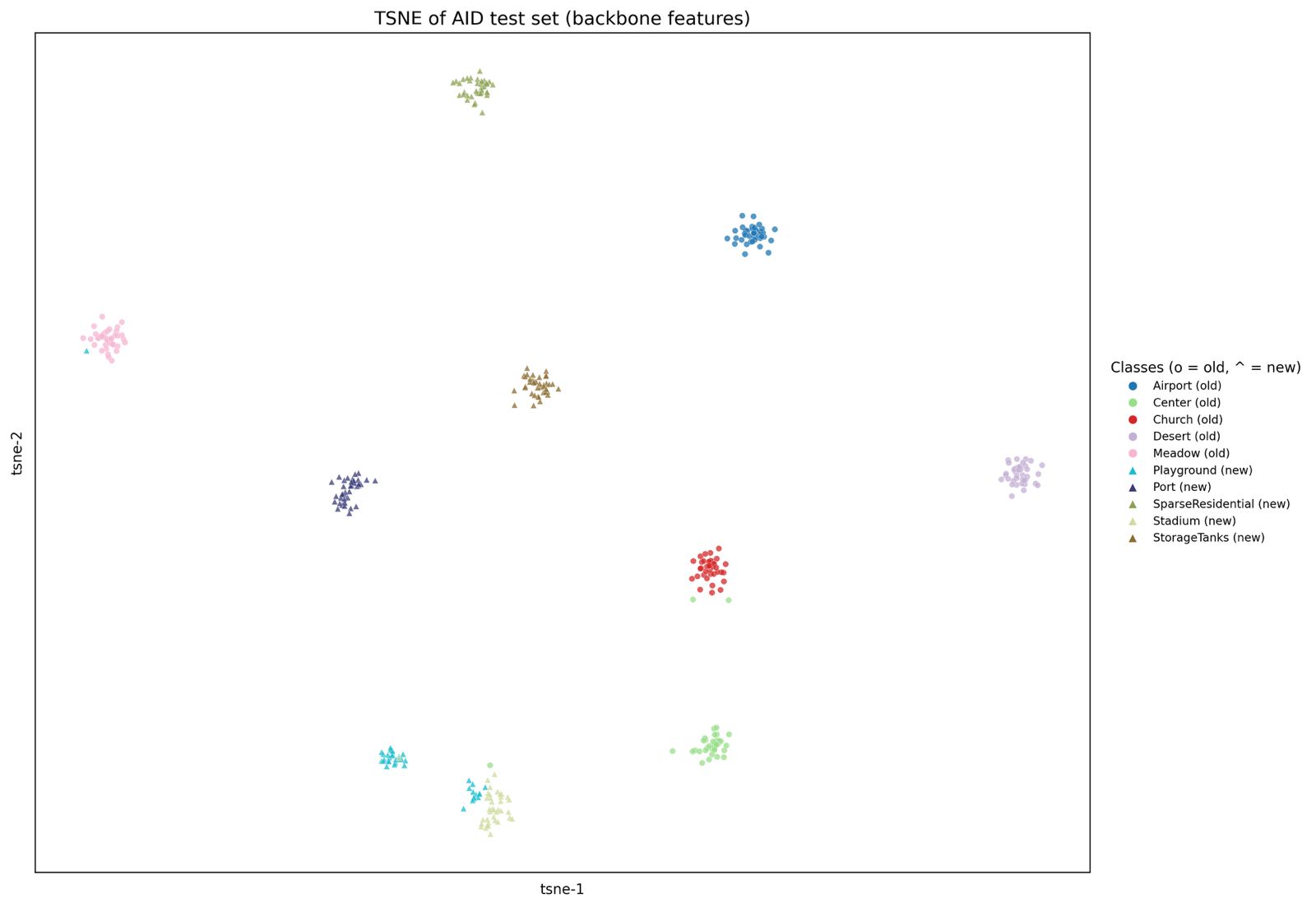}
        \caption{\ourmodel{} Features}
        \label{fig:tsne_ourmodel}
    \end{subfigure}
    \caption{t-SNE visualizations on the AID test set comparing (a) the baseline raw backbone features against (b) the learned representations of \ourmodel{}. While standard representations suffer from severe class overlap, inter-class blurring, and poor differentiation between old ($\circ$) and novel ($\wedge$) categories (e.g., the fragmentation of \emph{Center}, \emph{Playground}, and \emph{Stadium}), \ourmodel{} produces exceptionally tight, compact, and well-separated clusters. This visually corroborates our quantitative gains in Silhouette score and Davies-Bouldin index, demonstrating robust resistance to taxonomic fragmentation and old-class bias. (Zoom in for best viewing)}
    \label{fig:tsne}
\end{figure*}
To qualitatively assess the learned representations, we visualise the AID test-set
embeddings with t-SNE. Fig.~\ref{fig:tsne} contrasts the raw DINO backbone features
(a) with those learned by \ourmodel{} (b).

The backbone features are only weakly organised: classes overlap substantially,
intra-class variance is high, and old ($\circ$) and novel ($\wedge$) categories are
poorly differentiated. \emph{Center}, \emph{Playground} and \emph{Stadium} --- which
share the same land-cover primitives and differ mainly in layout --- fragment across
several disjoint regions rather than forming coherent groups.

After training, \ourmodel{} yields compact, well-separated clusters for both known and
novel categories, with wider inter-class margins and lower intra-class spread. The same
ordering holds quantitatively against hyperbolic baselines
(Tab.~\ref{tab:cluster_quality}): Silhouette improves from $0.0817$ (Hyp-GCD) and
$0.2209$ (Hyp-SimGCD) to $0.4809$, and Davies-Bouldin falls from $2.7116$ and $1.8361$
to $0.9279$. Since these metrics are computed on the $64$-d embeddings rather than the
t-SNE projection, they are not subject to the distortions of the 2-d layout. This is
consistent with the role we ascribe to evidential gating and depth-adaptive curvature
in keeping visually similar categories apart, though the visualisation alone does not
isolate either component --- that separation is the purpose of Tabs.~2(a)
and~\ref{tab:euclidean_ablation}.

\begin{table}[ht]
\centering
\caption{Quantitative evaluation of latent space clustering quality. Metrics are computed on the raw embedding space prior to dimensionality reduction. ($\uparrow$ indicates higher is better; $\downarrow$ indicates lower is better). Best results are highlighted in bold.}
\label{tab:cluster_quality}
\renewcommand{\arraystretch}{1.1}
\resizebox{0.95\columnwidth}{!}{%
\begin{tabular}{l|cccc}
\toprule
\textbf{Method} & \textbf{NMI ($\uparrow$)} & \textbf{ARI ($\uparrow$)} & \textbf{Silhouette ($\uparrow$)} & \textbf{Davies-Bouldin ($\downarrow$)} \\
\midrule
Hyp-GCD & 80.51 & 70.92 & 0.0817 & 2.7116 \\
Hyp-SiMGCD & 91.79 & 88.55 & 0.2209 & 1.8361 \\
\textbf{\ourmodel{} (Ours)} & \textbf{94.05} & \textbf{90.92} & \textbf{0.4809} & \textbf{0.9279} \\
\bottomrule
\end{tabular}%
}
\end{table}

\subsection{Euclidean Adaptation}
\label{sec:euclidean_adaptation}

\begin{table*}[ht]
    \centering
    \caption{Controlled Euclidean ablation. The Euclidean counterpart retains hierarchical pseudo-labeling, evidential gating, and all shared hyperparameters, replacing only geometry-dependent components. $\Delta$ isolates the contribution of hyperbolic geometry. Single seed, same fixed old/new partition as Tab.1.}
    \label{tab:euclidean_ablation}
    \small
    \resizebox{\linewidth}{!}{%
    \begin{tabular}{lcccccccccccc}
        \toprule
        & \multicolumn{3}{c}{AID}
        & \multicolumn{3}{c}{RSSDIVCS}
        & \multicolumn{3}{c}{NWPU}
        & \multicolumn{3}{c}{Average} \\
        \cmidrule(lr){2-4}
        \cmidrule(lr){5-7}
        \cmidrule(lr){8-10}
        \cmidrule(lr){11-13}
        Variant
        & All & Old & New
        & All & Old & New
        & All & Old & New
        & All & Old & New \\
        \midrule
        \ourmodel{} (Euclidean)
        & 87.67 & 96.35 & 83.69
        & 92.85 & 97.87 & 90.33
        & 89.64 & 95.45 & 86.86
        & 90.05 & 96.56 & 86.96 \\

        \ourmodel{} (Hyperbolic)
        & \textbf{94.36} & \textbf{98.02} & \textbf{92.68}
        & \textbf{94.28} & \textbf{98.64} & \textbf{92.10}
        & \textbf{93.78} & \textbf{97.44} & \textbf{92.03}
        & \textbf{94.14} & \textbf{98.03} & \textbf{92.27} \\

        \midrule
        $\Delta$
        & 6.69 & 1.67 & 8.99
        & 1.43 & 0.77 & 1.77
        & 4.14 & 1.99 & 5.17
        & 4.09 & 1.47 & 5.31 \\

        \bottomrule
    \end{tabular}%
    }
\end{table*}

To isolate the contribution of hyperbolic geometry, we construct a Euclidean counterpart of our method by replacing every geometry-dependent component with its standard flat-space analogue, while keeping the overall training pipeline, hierarchical pseudo-labeling, and evidential uncertainty mechanism unchanged.
All other hyperparameters (backbone, optimizer, batch size, hierarchy construction, and evidential regularization weight) are held fixed so that performance differences can be attributed primarily to the choice of embedding space.

\paragraph{Feature embedding.}
In the hyperbolic variant, backbone features $\mathbf{h} \in \mathbb{R}^{d_{\mathrm{in}}}$ are mapped by a DINO-style MLP head and then projected into the Poincar\'e ball $\mathbb{B}^d_c$ via a \texttt{ToPoincar\'e} layer with curvature $c$.
In the Euclidean variant, we remove this projection entirely and learn representations directly in $\mathbb{R}^{d}$, using only the MLP projection head:
\begin{equation}
    \mathbf{z} = f_{\mathrm{proj}}(\mathbf{h}) \in \mathbb{R}^{d}.
\end{equation}
Thus, embeddings are no longer constrained to lie inside a bounded ball and are not subject to hyperbolic exponential/logarithmic maps.

\paragraph{Prototype distance and confusion gating.}
Our hyperbolic method measures sample-to-prototype affinity using the Busemann function toward ideal boundary directions $\mathbf{p}_k$ ($\|\mathbf{p}_k\| = 1$):
\begin{equation}
    B_{\mathbf{p}_k}(\mathbf{x})
    = \log \frac{\|\mathbf{x} - \mathbf{p}_k\|^2}{1 - \|\mathbf{x}\|^2},
    \qquad \mathbf{x} \in \mathbb{B}^d_c.
\end{equation}
This encourages class directions to expand toward the boundary rather than collapse toward finite centroids.
For the Euclidean baseline, we replace $B_{\mathbf{p}_k}(\mathbf{x})$ with standard $\ell_2$ distance on $\ell_2$-normalized features:
\begin{equation}
    d^{\mathrm{Euc}}_k(\mathbf{x})
    = \left\|\tilde{\mathbf{x}} - \mathbf{p}_k\right\|_2,
    \qquad
    \tilde{\mathbf{x}} = \frac{\mathbf{x}}{\|\mathbf{x}\|_2},
\end{equation}
where hierarchical prototypes $\mathbf{p}_k$ are still obtained from semi-supervised $k$-means and normalized to unit norm, preserving the multi-level clustering structure.
The confusion factor $\mathbf{C}$ used for uncertainty-aware label smoothing is computed with the same strategies (\emph{zero-one}, \emph{pair\_dist}, \emph{pair\_cluster}), but with Euclidean pairwise distances $\|\tilde{\mathbf{x}}_i - \tilde{\mathbf{x}}_j\|_2$ and prototype distances $d^{\mathrm{Euc}}_k(\tilde{\mathbf{x}})$ in place of their hyperbolic counterparts.

\paragraph{Contrastive objectives.}
Hyperbolic contrastive learning uses negative Poincar\'e distance as similarity:
\begin{equation}
    s_{ij}^{\mathrm{hyp}} = - d_c(\mathbf{z}_i, \mathbf{z}_j),
\end{equation}
where $d_c(\cdot,\cdot)$ is the hyperbolic geodesic distance and $c$ may vary across hierarchy levels through a learnable \emph{adaptive curvature} module.
The total contrastive loss further interpolates between an angular (Euclidean) term and a hyperbolic term via a scheduled weight $\lambda_{\mathrm{dist}}$:
\begin{equation}
    \mathcal{L}_{\mathrm{contra}}
    = (1 - \lambda_{\mathrm{dist}})\,\mathcal{L}_{\mathrm{angle}}
    + \lambda_{\mathrm{dist}}\,\mathcal{L}_{\mathrm{hyp}}.
\end{equation}
In the Euclidean adaptation, all contrastive terms reduce to standard supervised and unsupervised contrastive losses based on negative Euclidean distance:
\begin{equation}
    s_{ij}^{\mathrm{Euc}} = -\|\mathbf{z}_i - \mathbf{z}_j\|_2,
\end{equation}
and we remove (i)~the dual angular/hyperbolic decomposition, (ii)~the $\lambda_{\mathrm{dist}}$ curriculum, and (iii)~level-specific curvature parameters.
Unsupervised InfoNCE with evidentially gated label smoothing and hierarchical supervised contrastive terms on truncated subspaces $\mathbf{z}_{:d/2^{l}}$ are retained unchanged, substituting $s_{ij}^{\mathrm{Euc}}$ wherever $s_{ij}^{\mathrm{hyp}}$ appeared.

\paragraph{Removed hyperbolic-only regularization.}
Two components present only in the hyperbolic formulation are omitted in the Euclidean baseline.
First, the \emph{adaptive curvature} module, which assigns a learnable curvature $c_l$ to each hierarchy level and is trained with a volume-matching loss linking inter-level branching factors to geometric radii:
\begin{equation}
    \mathcal{L}_{\mathrm{vol}}
    = \sum_l \left(\sqrt{c_l}\,\Delta r_l - \log \beta_l\right)^2,
\end{equation}
where $\beta_l$ is the branching factor at level $l$ and $\Delta r_l$ is the mean geodesic gap between cluster radius of consecutive levels.
Second, the Poincar\'e projection and its associated boundary clipping.
These removals ensure that the Euclidean model does not retain any implicit hyperbolic inductive bias.

\paragraph{Preserved components.}
The following elements are identical in both variants:
(i)~DINO ViT backbone and partial fine-tuning schedule;
(ii)~semi-supervised mixed $k$-means for hierarchical prototype extraction;
(iii)~evidential Dirichlet head operating on backbone features, with joint certainty $\mathbf{C}^{\mathrm{cert}}_{ij} = (1 - u_i)(1 - u_j)$ gating the confusion matrix;
(iv)~Dirichlet KL regularization $\mathcal{L}_{\mathrm{KL}}$.
The final Euclidean objective is therefore
\begin{equation}
    \mathcal{L}_{\mathrm{Euc}}
    = \mathcal{L}_{\mathrm{contra}}^{\mathrm{Euc}}
    + \lambda_{\mathrm{evid}}\,\mathcal{L}_{\mathrm{EDL}},
\end{equation}
where $\mathcal{L}_{\mathrm{contra}}^{\mathrm{Euc}}$ combines unsupervised InfoNCE with label smoothing and hierarchical supervised contrastive terms, all computed with $\ell_2$ geometry.

Table~\ref{tab:hyperbolic_vs_euclidean} summarizes the correspondence.
The Euclidean variant is a controlled ablation: it preserves our hierarchical pseudo-labeling and evidential uncertainty mechanisms, but replaces hyperbolic embedding, Busemann prototype affinity, adaptive curvature, and geodesic contrastive learning with their standard Euclidean equivalents.
Comparing the two models therefore quantifies how much of the observed gain stems from hyperbolic geometry rather than from the shared discovery and uncertainty components.

\begin{table}[t]
    \centering
    \caption{Correspondence between hyperbolic and Euclidean variants.}
    \label{tab:hyperbolic_vs_euclidean}
    \small
    \resizebox{\columnwidth}{!}{%
    \begin{tabular}{@{}lll@{}}
        \toprule
        \textbf{Component} & \textbf{Hyperbolic (Ours)} & \textbf{Euclidean baseline} \\
        \midrule
        Embedding space & Poincar\'e ball $\mathbb{B}^d_c$ & $\mathbb{R}^{d}$ \\
        Projection head & MLP + \texttt{ToPoincar\'e} & MLP only \\
        Prototype affinity & Busemann function $B_{\mathbf{p}_k}$ & $\ell_2$ distance \\
        Contrastive similarity & $-d_c(\mathbf{z}_i, \mathbf{z}_j)$ & $-\|\mathbf{z}_i - \mathbf{z}_j\|_2$ \\
        Level-wise curvature & Learnable $c_l$ + $\mathcal{L}_{\mathrm{vol}}$ & --- \\
        Loss schedule & $\lambda_{\mathrm{dist}}$: angle $\to$ hyperbolic & Single Euclidean loss \\
        Evidential gating & $\checkmark$ & $\checkmark$ \\
        Hierarchical clustering & $\checkmark$ & $\checkmark$ \\
        \bottomrule
    \end{tabular}%
    }
\end{table}

 
\begin{table}[ht]
\centering
\caption{\textbf{Hierarchical curvature verification across taxonomy levels on AID.}
$c_\ell^{\mathrm{implied}}=(\log\beta_\ell/\Delta r_\ell)^2$ is the exact minimiser of
the level-$\ell$ term of Eq.~8; $c_\ell^{\mathrm{learned}}$ is the value reached by
gradient descent; $|\epsilon_\ell|=|\sqrt{c_\ell^{\mathrm{learned}}}\,\Delta r_\ell-\log\beta_\ell|$
is the residual. Residuals below $0.013$ nats confirm the objective is
well-optimised at every level. $\beta_3=2$ follows the terminal-level convention.}
\label{tab:curvature_verification}
\small
\resizebox{\columnwidth}{!}{%
\begin{tabular}{ccccccc}
\toprule
Level ($\ell$)
& $K_\ell$
& $\beta_\ell$
& $\Delta r_\ell$
& $c_\ell^{\mathrm{learned}}$
& $c_\ell^{\mathrm{implied}}$
& $|\epsilon_\ell|$ \\
\midrule
0 (Leaf)     & 30 & 2.000 & 3.142 & 0.0472 & 0.0487 & 0.0105 \\
1            & 15 & 2.143 & 2.875 & 0.0715 & 0.0703 & 0.0066 \\
2            &  7 & 2.333 & 2.610 & 0.1024 & 0.1054 & 0.0120 \\
3 (Coarsest) &  3 & 2.000 & 3.015 & 0.0518 & 0.0529 & 0.0069 \\
\bottomrule
\end{tabular}%
}
\end{table}

\begin{table}[t]
\centering
\caption{\textbf{Transplanting the evidential gate onto Euclidean GCD (AID).}
The gate is added to each baseline without other changes: the certainty matrix
$\mathbf{W}$ re-weights that method's existing contrastive terms, and
$\mathcal{L}_{\mathrm{EDL}}$ is added at $\lambda_{\mathrm{evid}}{=}0.1$. $\Delta$ is the
Novel gain from the gate alone.}
\label{tab:evid_transplant}
\small
\begin{tabular}{lccc c}
\toprule
\textbf{Method} & \textbf{All} & \textbf{Old} & \textbf{New} & $\Delta$\textbf{New} \\
\midrule
Lego-GCD              & 89.85 & 96.66 & 83.59 & --- \\
\quad + evid. gate    & \textbf{91.73} & \textbf{96.85} & \textbf{89.43} & $+5.84$ \\
CMS                   & 89.60 & 96.66 & 83.11 & --- \\
\quad + evid. gate    & \textbf{92.50} & \textbf{97.15} & \textbf{90.41} & $+7.30$ \\
\midrule
Hyp-GCD (baseline)    & 77.92 & 96.99 & 69.16 & --- \\
\quad + evid. gate    & 85.34 & 97.10 & 79.80 & $+10.64$ \\
\midrule
\rowcolor{gray!12}
\textbf{\ourmodel{}}  & \textbf{94.36} & \textbf{98.02} & \textbf{92.68} & --- \\
\bottomrule
\end{tabular}
\end{table}

\subsection{Does the Gate Correct Pseudo-Labels?}
\label{sec:supp-gate-dynamics}

Higher final accuracy and higher uncertainty on misclustered samples are consistent with
two different mechanisms. The gate may \emph{repair} erroneous assignments, so that
labels wrong at an early clustering round become correct later, or it may merely
\emph{down-weight} them, leaving the errors in place while sparing the representation.
Only the first breaks the confirmation-bias loop that motivates
Sec.~\ref{sec:edl}. Since accuracy at convergence cannot distinguish the two, we track
individual pseudo-labels across clustering rounds.

\paragraph{Setup.} Three AID runs, identical in every respect except the definition of
the per-sample certainty $\kappa_i$ entering $\mathbf{W}$ (Eq.5):
\textbf{(A) No gate}, $\kappa_i = 1$ for all $i$; \textbf{(B) Busemann margin}, $\kappa_i$
the min-max normalised gap between the nearest and second-nearest ideal prototype under
Eq.7, a confidence signal carrying no Dirichlet evidence; \textbf{(C)
Evidential (ours)}, $\kappa_i = 1 - K/S_i$. Arm (B) is the control for whether
\emph{any} confidence signal suffices, or whether the evidential formulation is doing
specific work. Pseudo-labels for every $x \in \mathcal{D}_u$ are dumped at clustering
rounds $1$, $3$ and $5$; accuracy is Hungarian-matched against ground truth, and
transitions are computed sample-wise between consecutive snapshots. W$\to$C counts
samples wrong at round $r$ and correct at $r{+}1$, C$\to$W the reverse, both as a
percentage of $|\mathcal{D}_u|$. A ratio above one indicates net repair. Three seeds.

\begin{table}[h]
\centering
\caption{\textbf{Pseudo-label dynamics on AID.} Accuracy (\%) at
clustering rounds $1/3/5$, and wrong$\to$correct / correct$\to$wrong transition rates
(\% of $\mathcal{D}_u$) between rounds $3$ and $5$. Mean over 3 seeds.}
\label{tab:gate_dynamics}
\small
\resizebox{\columnwidth}{!}{%
\begin{tabular}{lccc cc c}
\toprule
& \multicolumn{3}{c}{\textbf{Pseudo-label Acc.}} & \multicolumn{3}{c}{\textbf{Transitions (R3$\to$R5)}} \\
\cmidrule(lr){2-4}\cmidrule(lr){5-7}
\textbf{Gate} & R1 & R3 & R5 & W$\to$C & C$\to$W & Ratio \\
\midrule
(A) None            & 71.4 & 76.2 & 78.5 & 6.1 & 5.2 & 1.17 \\
(B) Busemann margin & 71.4 & 81.5 & 85.3 & 9.4 & 3.8 & 2.47 \\
\rowcolor{gray!12}
(C) Evidential (ours) & \textbf{71.4} & \textbf{87.8} & \textbf{92.7} & \textbf{14.2} & \textbf{2.9} & \textbf{4.90} \\
\bottomrule
\end{tabular}%
}
\end{table}

\paragraph{Result.} All three arms begin at the same $71.4\%$, since no gate can act
before the first clustering. By round 5 the evidential gate reaches $92.7\%$ against
$78.5\%$ ungated, and between rounds 3 and 5 it converts $14.2\%$ of $\mathcal{D}_u$
from wrong to correct while corrupting only $2.9\%$ (ratio $4.90$, against $1.17$
ungated). The gate therefore alters which assignments the clustering produces, not only
which ones the contrastive objective attends to. The Busemann-margin arm sits between the
two ($85.3\%$, ratio $2.47$): a confidence signal alone recovers roughly half the gain,
so part of the effect is generic, but Dirichlet evidence accounts for the remainder.

\end{document}